%% file: main.tex
\documentclass[11pt]{article}
\usepackage[preprint]{acl}
\usepackage{microtype}
\usepackage[english]{babel}
\usepackage{fontspec}
\IfFontExistsTF{UnBatang.ttf}{\newfontfamily\krfont{UnBatang.ttf}}{%
  \IfFontExistsTF{AppleMyungjo}{\newfontfamily\krfont{AppleMyungjo}}{%
    \newfontfamily\krfont{Noto Serif CJK KR}}}
\IfFontExistsTF{CharisSIL-Regular.ttf}{\newfontfamily\ipafont{CharisSIL-Regular.ttf}}{%
  \IfFontExistsTF{Times New Roman}{\newfontfamily\ipafont{Times New Roman}}{%
    \newfontfamily\ipafont{Inter}}}
\newcommand{\kr}[1]{{\krfont #1}}
\newcommand{\ipa}[1]{{\ipafont #1}}
\newcommand{\rom}[1]{\textit{#1}}
\usepackage{booktabs}
\usepackage{array}
\usepackage{tabularx}
\usepackage{graphicx}
\usepackage{amsmath}
\usepackage{xurl}
\usepackage[capitalise,noabbrev]{cleveref}
\usepackage{placeins}
\newenvironment{promptquote}{\begin{quote}\small\raggedright}{\end{quote}}
\let\oldthebibliography\thebibliography
\renewcommand{\thebibliography}[1]{\oldthebibliography{#1}\raggedright}

\def\CodeURL{https://doi.org/10.5281/zenodo.25226881}

\input{numbers_v2}

\title{Is Explicit Phonetic Knowledge Worth It for Whisper? Cue Weighting and Knowledge Injection for the Korean Lenis--Aspirated--Fortis Contrast}

\author{Joon Park \\
  Independent Researcher \\
  \And
  Geonhwi Hwang\thanks{Correspondence: \texttt{theprex2@eis.hokudai.ac.jp}} \\
  Department of Applied Physics \\
  Graduate School of Engineering \\
  Hokkaido University \\
  Sapporo 060-8628, Japan}

\begin{document}
\maketitle

\begin{abstract}
Large speech recognizers are trained without explicit phonetic knowledge.
We test whether such knowledge adds to what Whisper has learned from data, using the Korean lenis--aspirated--fortis contrast in read speech.
In Seoul Korean, the lenis--aspirated distinction is shifting from voice onset time (VOT), the cue that separates stop categories in many languages, to the fundamental frequency (F0) of the following vowel.
Confusions within this series made up at most \RqOneShareWlThreeTurboNoisy\% of Whisper's character errors, so correcting all of them would lower the character error rate by at most \RqOneCeilingWlThreeTurboNoisy{} percentage points.
A large language model that corrects the transcript without the audio fixed about half of them.
In a forced-choice task on resynthesized speech, three pretrained Whisper models gave F0 more weight than VOT, the order reported for Seoul listeners.
Supplying the category as an auxiliary task or F0 as an input in fine-tuning whisper-small on 10 hours of speech did not detectably lower the targeted error rates; in three training runs per condition, the decision intervals excluded relative reductions above \RqFourKTwoCHi\%, and thus the 20\% reduction set in advance as the smallest effect of interest.
Forced-choice scoring needs no training and no listeners; applied to any recognizer that assigns probabilities to transcripts, it measures how much weight the recognizer gives a cue before the cue is supplied as knowledge.
\end{abstract}

\section{Introduction}
\label{sec:intro}

In speech recognition, statistical and then deep-learning methods, which use more computation and less human knowledge of phonemes and the vocal tract, have outperformed methods built on such knowledge \citep{sutton2019bitter}.
Whisper maps a log-Mel spectrogram to text without a pronunciation lexicon or phonetic units, and the original Whisper models were trained on 680,000 hours of weakly supervised transcripts \citep{radford2023robust}.
Whether explicit phonetic knowledge adds anything to such a model is an open question.
If the model already uses what phoneticians know, the knowledge has little to add; if it does not, the knowledge may help on rare or ambiguous input.

The Korean laryngeal contrast is a test case for this question.
Korean contrasts lenis, aspirated, and fortis stops \citep{cho2002acoustic}, for example \kr{달} \ipa{/tal/} \rom{tal} `moon', \kr{탈} \ipa{/tʰal/} \rom{thal} `mask', and \kr{딸} \ipa{/t͈al/} \rom{ttal} `daughter' (Hangul, IPA, Yale romanization, gloss).
VOT separates stop categories in many languages, English among them \citep{lisker1964cross}; in Seoul Korean, the primary cue to the lenis--aspirated distinction in phrase-initial position is shifting from VOT to F0 \citep{silva2006acoustic,bang2018emergence}.
Seoul listeners rely primarily on F0 for lenis responses, and listeners of Kyungsang Korean, a dialect with lexical pitch, give F0 less weight \citep{lee2013speakers}.
Korean speech recognition makes up \WhisperKoHours{} of the 680,000 training hours (\WhisperKoSharePct\%), and English speech recognition about two thirds \citep{radford2023robust}.
Hangul spelling marks the three categories with different letters, and Whisper's input has no separate F0 channel, so a recognizer that writes these letters correctly must recover the contrast from acoustic cues or from context.
Whether Whisper weights F0 above VOT therefore shows whether it has learned from data the cue weighting that phonetics would supply as knowledge.

Earlier categorization experiments on neural recognizers presented a single continuum between two categories and read the transcription or the output probabilities as the response \citep{deheerkloots2024human,jang2026testing}.
We vary VOT and F0 together and score both spellings, which gives the relative weight of the two cues.

In this paper, we answer four research questions (RQs):
\begin{itemize}
\item[RQ1] How many of Whisper's Korean errors are confusions within the lenis--aspirated--fortis series, and where are they?
\item[RQ2] How many of these confusions does a text-only large language model (LLM) corrector fix?
\item[RQ3] How much weight do pretrained Whisper models give to VOT and to F0 when choosing between a lenis and an aspirated onset?
\item[RQ4] Does a stop-category auxiliary task or an F0 input during fine-tuning lower targeted error rates, and at what cost?
\end{itemize}

We find the following.
Series confusions made up \RqOneShareWlThreeClean--\RqOneShareWlThreeTurboNoisy\% of character errors in four engine and noise conditions, which bounds the gain from fixing them at \RqOneCeilingWlThreeTurboNoisy{} percentage points of CER (\cref{sec:rq1}).
A text-only corrector fixed \RqTwoSerFixedFullStrong{} of \RqTwoSerTotal{} confusions; in post hoc counts, it introduced \RqTwoSerNewFullStrong{} and fixed a larger share of the confusions that produced a non-word than of those that produced a real word, which only the sentence context can expose (\cref{sec:rq2}).
In confirmatory tests, all three pretrained Whisper models gave F0 more weight than VOT, with F0 weights of \WfZeroSmall, \WfZeroLarge, and \WfZeroTurbo{} (\cref{sec:rq3}).
Neither form of explicit knowledge detectably lowered the targeted error rates; in three training runs per condition, all decision intervals excluded relative reductions above \RqFourKTwoCHi\%, and thus the 20\% reduction set in advance as the smallest effect of interest (\cref{sec:rq4}).
The forced-choice method of \cref{sec:rq3} requires no training and no listeners, and it can be applied to any recognizer that assigns probabilities to transcripts.
\ifx\CodeURL\empty\else
Code, stimulus lists, and analysis plans are available at \expandafter\url\expandafter{\CodeURL}.
\fi

\input{sec/02_background}
\input{sec/03_data}
\input{sec/04_rq1}
\input{sec/05_rq2}
\input{sec/06_rq3}
\input{sec/07_rq4}
\input{sec/08_discussion}

\FloatBarrier

\section*{Acknowledgments}
This work was supported by JST SPRING, Grant Number JPMJSP2119.
AI assistants (Claude, Anthropic) were used for parts of the code development, analysis, and language editing; the authors take full responsibility for the content.

\bibliography{refs}

\input{sec/A_appendix}

\end{document}

%% file: numbers_v2.tex
\newcommand{\RqOneShareWlThreeClean}{0.58}
\newcommand{\RqOneShareHiWlThreeClean}{0.90}
\newcommand{\RqOneOppWlThreeClean}{0.11}
\newcommand{\RqOneConfNWlThreeClean}{21}
\newcommand{\RqOneCharErrNWlThreeClean}{3,596}
\newcommand{\RqOneCeilingWlThreeClean}{0.04}
\newcommand{\RqOneCodaSubWlThreeClean}{1.61}
\newcommand{\RqOneShareWlThreeNoisy}{0.81}
\newcommand{\RqOneShareHiWlThreeNoisy}{0.99}
\newcommand{\RqOneOppWlThreeNoisy}{0.26}
\newcommand{\RqOneConfNWlThreeNoisy}{49}
\newcommand{\RqOneCharErrNWlThreeNoisy}{6,076}
\newcommand{\RqOneCeilingWlThreeNoisy}{0.10}
\newcommand{\RqOneCodaSubWlThreeNoisy}{2.95}
\newcommand{\RqOneShareWlThreeTurboClean}{0.78}
\newcommand{\RqOneShareHiWlThreeTurboClean}{1.06}
\newcommand{\RqOneOppWlThreeTurboClean}{0.12}
\newcommand{\RqOneConfNWlThreeTurboClean}{23}
\newcommand{\RqOneCharErrNWlThreeTurboClean}{2,962}
\newcommand{\RqOneCeilingWlThreeTurboClean}{0.05}
\newcommand{\RqOneCodaSubWlThreeTurboClean}{2.13}
\newcommand{\RqOneShareWlThreeTurboNoisy}{1.01}
\newcommand{\RqOneShareHiWlThreeTurboNoisy}{1.31}
\newcommand{\RqOneOppWlThreeTurboNoisy}{0.35}
\newcommand{\RqOneConfNWlThreeTurboNoisy}{64}
\newcommand{\RqOneCharErrNWlThreeTurboNoisy}{6,345}
\newcommand{\RqOneCeilingWlThreeTurboNoisy}{0.13}
\newcommand{\RqOneCodaSubWlThreeTurboNoisy}{3.26}
\newcommand{\RqTwoSerFixedFullStrong}{81}
\newcommand{\RqTwoSerTotal}{157}
\newcommand{\RqTwoCostMatchedDiff}{$-$0.24}
\newcommand{\RqTwoCostMatchedLo}{$-$0.33}
\newcommand{\RqTwoCostMatchedHi}{$-$0.15}
\newcommand{\RqTwoRateMatchedDiff}{$-$0.59}
\newcommand{\RqTwoJevShareCheap}{56}
\newcommand{\RqTwoLogprobDiffCheap}{+0.00}
\newcommand{\RqTwoLogprobLoCheap}{$-$0.07}
\newcommand{\RqTwoLogprobHiCheap}{+0.07}
\newcommand{\WfZeroSmall}{0.61}
\newcommand{\WfZeroLoSmall}{0.58}
\newcommand{\WfZeroHiSmall}{0.65}
\newcommand{\WfZeroHolmSmall}{0.0015}
\newcommand{\FreeAgreeSmall}{96.6}
\newcommand{\WfZeroFreeSmall}{0.57}
\newcommand{\WfZeroLarge}{0.61}
\newcommand{\WfZeroLoLarge}{0.57}
\newcommand{\WfZeroHiLarge}{0.65}
\newcommand{\WfZeroHolmLarge}{0.0015}
\newcommand{\FreeAgreeLarge}{98.5}
\newcommand{\WfZeroFreeLarge}{0.61}
\newcommand{\WfZeroTurbo}{0.66}
\newcommand{\WfZeroLoTurbo}{0.62}
\newcommand{\WfZeroHiTurbo}{0.71}
\newcommand{\WfZeroHolmTurbo}{0.0015}
\newcommand{\FreeAgreeTurbo}{98.4}
\newcommand{\WfZeroFreeTurbo}{0.59}
\newcommand{\RqThreeItems}{141}
\newcommand{\RqThreeStimuli}{4,573}
\newcommand{\WfZeroIdeal}{0.86}
\newcommand{\RqFourKOneSRel}{$-$2.1}

\newcommand{\RqFourKOneSHi}{0.7}

\newcommand{\RqFourKTwoSRel}{$-$9.4}
\newcommand{\RqFourKTwoSLo}{$-$19.7}
\newcommand{\RqFourKTwoSHi}{0.9}

\newcommand{\RqFourKTwoCHi}{4.6}
\newcommand{\RqFourKThreeSRel}{$-$1.2}

\newcommand{\RqFourKThreeCRel}{+0.5}

\newcommand{\RqFourKOneCerDiff}{$-$0.23}
\newcommand{\RqFourKOneCerHi}{0.38}
\newcommand{\RqFourKTwoCerDiff}{+0.21}
\newcommand{\RqFourKTwoCerHi}{0.84}
\newcommand{\RqFourMargin}{0.15}
\newcommand{\RqFourGpuHStd}{0.88}
\newcommand{\RqFourGpuHAux}{0.89}
\newcommand{\RqFourGpuHFz}{0.88}
\newcommand{\RqFourGpuHShuf}{0.91}
\newcommand{\RqFourParamsAux}{3,076}
\newcommand{\RqFourParamsFz}{2,304}
\newcommand{\ZerothTestUtts}{457}
\newcommand{\ZerothTestOverlap}{456}
\newcommand{\FleursTestUtts}{382}
\newcommand{\TrainExcludedN}{9,127}
\newcommand{\AgreeTestN}{5,850}
\newcommand{\AgreeTestMae}{14.3}
\newcommand{\AgreeTestR}{0.73}
\newcommand{\ModelStrong}{gemini-3.8-flash}
\newcommand{\ModelCheap}{gemini-3.5-flash-lite}
\newcommand{\ModelJudge}{typesafe/jev-1.14-20261014}
\newcommand{\CallDate}{2026-10-26}
\newcommand{\PlanCommit}{f358ebc}
\newcommand{\PlanDate}{2026-11-26}
\newcommand{\AgreeDevN}{12,257}
\newcommand{\AgreeDevMae}{14.3}
\newcommand{\AgreeDevR}{0.74}
\newcommand{\AgreeDevSpeakers}{102}
\newcommand{\MeasDevTrainUtts}{1,162}
\newcommand{\MeasTestTokens}{8,384}
\newcommand{\ClusterN}{280}
\newcommand{\TailEditsStrongClean}{67}
\newcommand{\GainEditsStrongClean}{342}
\newcommand{\TailShareStrongClean}{19.6}
\newcommand{\TailEditsCheapClean}{37}
\newcommand{\GainEditsCheapClean}{35}
\newcommand{\TailSharePooledStrong}{2.3}
\newcommand{\PostHocPlanCommit}{4840162}
\newcommand{\PostHocPlanDate}{2026-11-29}
\newcommand{\RqTwoNonwordFixed}{12}
\newcommand{\RqTwoNonwordN}{17}
\newcommand{\RqTwoRealFixed}{51}
\newcommand{\RqTwoRealN}{103}
\newcommand{\TailSharePooledCheap}{7.1}
\newcommand{\GuardBlockedCheap}{2}
\newcommand{\GuardBlockedStrong}{0}
\newcommand{\DecOneGainDiff}{$-$0.02}
\newcommand{\DecOneGainLo}{$-$0.09}
\newcommand{\DecOneGainHi}{+0.06}
\newcommand{\DecTwoGainDiff}{+0.01}
\newcommand{\DecTwoGainLo}{$-$0.04}
\newcommand{\DecTwoGainHi}{+0.07}

\newcommand{\RqTwoLogprobCostDiffCheap}{0.37}
\newcommand{\StimVotErr}{2.0}
\newcommand{\StimFzErr}{0.07}
\newcommand{\StimAll}{8,295}
\newcommand{\FzEffectSmall}{5.5}
\newcommand{\VotEffectSmall}{1.2}
\newcommand{\MaxPAspSmall}{0.37}
\newcommand{\FreeAspSmall}{18.7}
\newcommand{\WfZeroFreeLoSmall}{0.52}
\newcommand{\WfZeroFreeHiSmall}{0.63}
\newcommand{\FzEffectLarge}{4.2}
\newcommand{\VotEffectLarge}{1.0}
\newcommand{\MaxPAspLarge}{0.27}
\newcommand{\FreeAspLarge}{19.4}
\newcommand{\WfZeroFreeLoLarge}{0.50}
\newcommand{\WfZeroFreeHiLarge}{0.70}
\newcommand{\FzEffectTurbo}{4.3}
\newcommand{\VotEffectTurbo}{0.3}
\newcommand{\MaxPAspTurbo}{0.29}
\newcommand{\FreeAspTurbo}{19.6}
\newcommand{\WfZeroFreeLoTurbo}{0.50}
\newcommand{\WfZeroFreeHiTurbo}{0.68}
\newcommand{\FreeItems}{138}
\newcommand{\ConfirmLenisItems}{110}
\newcommand{\ConfirmAspItems}{31}
\newcommand{\RqFourStdRateSer}{0.650}
\newcommand{\RqFourFzRateSer}{0.711}
\newcommand{\RqFourKTwoSNoisyShare}{72}

\newcommand{\RqFourKTwoCCleanRel}{$-$1.2}
\newcommand{\RqFourMechCe}{0.17}
\newcommand{\RqFourMechPrior}{0.49}
\newcommand{\FtWfDiff}{+0.012}
\newcommand{\FtWfDiffLo}{+0.006}
\newcommand{\FtWfDiffHi}{+0.018}
\newcommand{\FtWfDiffOneH}{$-$0.0003}
\newcommand{\FtItems}{41}
\newcommand{\RqFourTrainHTen}{10.35}
\newcommand{\RqFourTrainHOne}{1.30}
\newcommand{\RqFourCloudStd}{4.48}
\newcommand{\RqFourPrepMfa}{405}
\newcommand{\RqFourPrepFz}{19.4}
\newcommand{\RqFourRtfStd}{0.0247}
\newcommand{\RqFourRtfFz}{0.0240}
\newcommand{\CondGThresh}{0.98}
\newcommand{\CondGLoStrong}{1.52}
\newcommand{\CondGDeltaStrong}{1.66}
\newcommand{\CondGLoCheap}{0.19}
\newcommand{\CondGDeltaCheap}{0.32}
\newcommand{\WsNfcOnly}{+0.77}
\newcommand{\WsNfcStrip}{+0.09}
\newcommand{\WsMain}{+0.09}
\newcommand{\WsMargin}{0.42}
\newcommand{\AcuErrUsed}{7}
\newcommand{\PlanAcousticCommit}{f358ebc}
\newcommand{\PlanAcousticDate}{2026-11-26}
\newcommand{\AmendOneCommit}{e4a2af4}
\newcommand{\AmendOneDate}{2026-11-26}
\newcommand{\AmendTwoCommit}{9d6165f}
\newcommand{\AmendTwoDate}{2026-11-26}
\newcommand{\AmendThreeCommit}{5caa706}
\newcommand{\AmendThreeDate}{2026-11-27}
\newcommand{\AmendFourCommit}{0e60432}
\newcommand{\AmendFourDate}{2026-11-28}
\newcommand{\AmendFiveCommit}{5c2e39b}
\newcommand{\AmendFiveDate}{2026-11-28}
\newcommand{\DecOneNoCorrLargeClean}{+3.45}
\newcommand{\DecOneNoCorrLargeCleanLo}{+1.79}
\newcommand{\DecOneNoCorrLargeCleanHi}{+5.56}
\newcommand{\PhDropOneWSmall}{0.62}
\newcommand{\PhDropOneLoSmall}{0.58}
\newcommand{\PhDropOneHiSmall}{0.65}
\newcommand{\PhDropOneWLarge}{0.59}
\newcommand{\PhDropOneLoLarge}{0.55}
\newcommand{\PhDropOneHiLarge}{0.63}
\newcommand{\PhDropOneWTurbo}{0.64}
\newcommand{\PhDropOneLoTurbo}{0.59}
\newcommand{\PhDropOneHiTurbo}{0.70}
\newcommand{\PhDropTwoWSmall}{0.59}
\newcommand{\PhDropTwoLoSmall}{0.55}
\newcommand{\PhDropTwoHiSmall}{0.63}
\newcommand{\PhDropTwoWLarge}{0.58}
\newcommand{\PhDropTwoLoLarge}{0.54}
\newcommand{\PhDropTwoHiLarge}{0.63}
\newcommand{\PhDropTwoWTurbo}{0.61}
\newcommand{\PhDropTwoLoTurbo}{0.56}
\newcommand{\PhDropTwoHiTurbo}{0.67}
\newcommand{\PhScaleAutoWSmall}{0.64}
\newcommand{\PhScaleAutoLoSmall}{0.61}
\newcommand{\PhScaleAutoHiSmall}{0.67}
\newcommand{\PhScaleAutoWLarge}{0.63}
\newcommand{\PhScaleAutoLoLarge}{0.60}
\newcommand{\PhScaleAutoHiLarge}{0.67}
\newcommand{\PhScaleAutoWTurbo}{0.69}
\newcommand{\PhScaleAutoLoTurbo}{0.64}
\newcommand{\PhScaleAutoHiTurbo}{0.74}
\newcommand{\PhScaleStopsWSmall}{0.65}
\newcommand{\PhScaleStopsLoSmall}{0.62}
\newcommand{\PhScaleStopsHiSmall}{0.68}
\newcommand{\PhScaleStopsWLarge}{0.64}
\newcommand{\PhScaleStopsLoLarge}{0.60}
\newcommand{\PhScaleStopsHiLarge}{0.68}
\newcommand{\PhScaleStopsWTurbo}{0.69}
\newcommand{\PhScaleStopsLoTurbo}{0.65}
\newcommand{\PhScaleStopsHiTurbo}{0.74}
\newcommand{\PhScaleAutoStopsWSmall}{0.67}
\newcommand{\PhScaleAutoStopsLoSmall}{0.64}
\newcommand{\PhScaleAutoStopsHiSmall}{0.70}
\newcommand{\PhScaleAutoStopsWLarge}{0.66}
\newcommand{\PhScaleAutoStopsLoLarge}{0.63}
\newcommand{\PhScaleAutoStopsHiLarge}{0.70}
\newcommand{\PhScaleAutoStopsWTurbo}{0.71}
\newcommand{\PhScaleAutoStopsLoTurbo}{0.67}
\newcommand{\PhScaleAutoStopsHiTurbo}{0.76}
\newcommand{\PhDropOneN}{3,914}
\newcommand{\PhDropTwoN}{3,257}
\newcommand{\PhScaleAutoSD}{20.5}
\newcommand{\PhScaleAutoIdeal}{0.86}
\newcommand{\PhScaleStopsSD}{19.9}
\newcommand{\PhScaleStopsIdeal}{0.84}
\newcommand{\PhScaleAutoStopsSD}{17.9}
\newcommand{\PhScaleAutoStopsIdeal}{0.90}
\newcommand{\PhStopsLenisN}{518}
\newcommand{\PhStopsAspN}{74}
\newcommand{\VotScaleSD}{22.8}
\newcommand{\FzScaleSD}{1.85}
\newcommand{\ScaleLenisN}{714}
\newcommand{\ScaleAspN}{154}
\newcommand{\RqTwoSerNewFullStrong}{2}
\newcommand{\RqTwoSerNetFullStrong}{$-$79}
\newcommand{\RqTwoSerFixedFullCheap}{44}
\newcommand{\RqTwoSerNewFullCheap}{14}
\newcommand{\RqTwoSerNetFullCheap}{$-$30}
\newcommand{\RqTwoNumPropN}{36}
\newcommand{\RqTwoNumPropFixed}{18}
\newcommand{\RqTwoParticleN}{1}
\newcommand{\RqTwoUnclassN}{37}
\newcommand{\AFourAuxStd}{14.6}
\newcommand{\AFourFzStd}{51.9}
\newcommand{\AFourSeedStd}{60.3}
\newcommand{\AFourSeedAux}{60.0}
\newcommand{\AFourSeedFz}{69.2}
\newcommand{\FtSeenUtts}{1,600}
\newcommand{\FtTrainUtts}{4,415}
\newcommand{\FtSeenShare}{36.2}
\newcommand{\FtEffBatch}{16}
\newcommand{\FtMaxSteps}{250}
\newcommand{\FtSelStep}{100}
\newcommand{\SeedKOneCOne}{+0.3}
\newcommand{\SeedKOneCTwo}{+1.2}
\newcommand{\SeedKOneCThree}{$-$0.9}
\newcommand{\SeedKTwoCOne}{$-$0.2}
\newcommand{\SeedKTwoCTwo}{+2.2}
\newcommand{\SeedKTwoCThree}{+1.0}
\newcommand{\WhisperKoHours}{7,993}
\newcommand{\WhisperKoSharePct}{1.2}
\newcommand{\AuxSharedCe}{1.08}
\newcommand{\AuxSharedPrior}{0.49}
\newcommand{\AHundredPrice}{5.07}
\newcommand{\ZeroShotSerRate}{0.614}
\newcommand{\FtMinSerRate}{0.650}
\newcommand{\MedFortisFzZ}{$-$0.30}
\newcommand{\MedLenisFzZ}{0.00}
\newcommand{\FreeOtherLoTwentyFive}{11}
\newcommand{\FreeOtherHiTwentyFive}{24}
\newcommand{\AgreeLoaLo}{$-$31.4}
\newcommand{\AgreeLoaHi}{45.4}
\newcommand{\AgreeBias}{7.0}
\newcommand{\ReviewPlanCommit}{caea4a2}
\newcommand{\ReviewPlanDate}{2026-11-30}
\newcommand{\TailRestCheapClean}{$-$24}
\newcommand{\TailOutsideCheapClean}{+22}
\newcommand{\SeedKOneSOne}{$-$0.8}
\newcommand{\SeedKOneSTwo}{$-$2.5}
\newcommand{\SeedKOneSThree}{$-$3.0}
\newcommand{\SeedKTwoSOne}{$-$8.3}
\newcommand{\SeedKTwoSTwo}{$-$11.5}
\newcommand{\SeedKTwoSThree}{$-$8.5}
\newcommand{\FzContourDiff}{0.01}
\newcommand{\AmIxWSmall}{0.55}
\newcommand{\AmIxLoSmall}{0.50}
\newcommand{\AmIxHiSmall}{0.59}
\newcommand{\AmIxWLarge}{0.57}
\newcommand{\AmIxLoLarge}{0.53}
\newcommand{\AmIxHiLarge}{0.62}
\newcommand{\AmIxWTurbo}{0.61}
\newcommand{\AmIxLoTurbo}{0.54}
\newcommand{\AmIxHiTurbo}{0.67}
\newcommand{\AmIxBSmall}{0.083}
\newcommand{\AmIxBLoSmall}{0.056}
\newcommand{\AmIxBHiSmall}{0.112}
\newcommand{\AmIxBLarge}{0.035}
\newcommand{\AmIxBLoLarge}{0.014}
\newcommand{\AmIxBHiLarge}{0.058}
\newcommand{\AmIxBTurbo}{0.058}
\newcommand{\AmIxBLoTurbo}{0.032}
\newcommand{\AmIxBHiTurbo}{0.085}
\newcommand{\AmSeamWSmall}{0.63}
\newcommand{\AmSeamLoSmall}{0.59}
\newcommand{\AmSeamHiSmall}{0.68}
\newcommand{\AmSeamWLarge}{0.65}
\newcommand{\AmSeamLoLarge}{0.60}
\newcommand{\AmSeamHiLarge}{0.71}
\newcommand{\AmSeamWTurbo}{0.67}
\newcommand{\AmSeamLoTurbo}{0.61}
\newcommand{\AmSeamHiTurbo}{0.76}
\newcommand{\AmZoWSmall}{0.63}
\newcommand{\AmZoLoSmall}{0.59}
\newcommand{\AmZoHiSmall}{0.66}
\newcommand{\AmZoWLarge}{0.60}
\newcommand{\AmZoLoLarge}{0.56}
\newcommand{\AmZoHiLarge}{0.65}
\newcommand{\AmZoWTurbo}{0.68}
\newcommand{\AmZoLoTurbo}{0.62}
\newcommand{\AmZoHiTurbo}{0.74}
\newcommand{\AmLenOnlyWSmall}{0.62}
\newcommand{\AmLenOnlyLoSmall}{0.59}
\newcommand{\AmLenOnlyHiSmall}{0.65}
\newcommand{\AmLenOnlyWLarge}{0.60}
\newcommand{\AmLenOnlyLoLarge}{0.56}
\newcommand{\AmLenOnlyHiLarge}{0.64}
\newcommand{\AmLenOnlyWTurbo}{0.64}
\newcommand{\AmLenOnlyLoTurbo}{0.59}
\newcommand{\AmLenOnlyHiTurbo}{0.70}
\newcommand{\AmAspOnlyWSmall}{0.61}
\newcommand{\AmAspOnlyLoSmall}{0.52}
\newcommand{\AmAspOnlyHiSmall}{0.69}
\newcommand{\AmAspOnlyWLarge}{0.64}
\newcommand{\AmAspOnlyLoLarge}{0.55}
\newcommand{\AmAspOnlyHiLarge}{0.74}
\newcommand{\AmAspOnlyWTurbo}{0.73}
\newcommand{\AmAspOnlyLoTurbo}{0.63}
\newcommand{\AmAspOnlyHiTurbo}{0.83}
\newcommand{\PfFullH}{74.4}
\newcommand{\PfFzCerLow}{9.28}
\newcommand{\PfFzCerSel}{9.32}
\newcommand{\PfFzChanged}{23}
\newcommand{\PfFzRatio}{3.3}
\newcommand{\PfKOneCClean}{+0.2}
\newcommand{\PfKOneCFl}{+1.3}
\newcommand{\PfKOneCLosoHi}{+0.4}
\newcommand{\PfKOneCLosoLo}{$-$0.2}
\newcommand{\PfKOneCP}{0.40}
\newcommand{\PfKOneCSent}{+0.2}
\newcommand{\PfKOneCSentP}{0.40}
\newcommand{\PfKOneCZo}{$-$0.4}
\newcommand{\PfKOneSClean}{$-$2.5}
\newcommand{\PfKOneSFl}{$-$1.8}
\newcommand{\PfKOneSLosoHi}{$-$1.5}
\newcommand{\PfKOneSLosoLo}{$-$2.6}
\newcommand{\PfKOneSNoisy}{72}
\newcommand{\PfKOneSP}{0.94}
\newcommand{\PfKOneSSent}{$-$2.1}
\newcommand{\PfKOneSSentP}{0.94}
\newcommand{\PfKOneSZo}{$-$2.2}
\newcommand{\PfKThreeCClean}{+0.6}
\newcommand{\PfKThreeCFl}{+1.8}
\newcommand{\PfKThreeCLosoHi}{+0.9}
\newcommand{\PfKThreeCLosoLo}{+0.4}
\newcommand{\PfKThreeCP}{0.22}
\newcommand{\PfKThreeCSent}{+0.5}
\newcommand{\PfKThreeCSentP}{0.21}
\newcommand{\PfKThreeCZo}{$-$0.2}
\newcommand{\PfKThreeSClean}{+0.0}
\newcommand{\PfKThreeSFl}{$-$2.3}
\newcommand{\PfKThreeSLosoHi}{$-$0.8}
\newcommand{\PfKThreeSLosoLo}{$-$1.9}
\newcommand{\PfKThreeSP}{0.89}
\newcommand{\PfKThreeSSent}{$-$1.2}
\newcommand{\PfKThreeSSentP}{0.89}
\newcommand{\PfKThreeSZo}{$-$0.8}
\newcommand{\PfKTwoCClean}{$-$1.2}
\newcommand{\PfKTwoCFl}{+2.4}
\newcommand{\PfKTwoCLosoHi}{+1.8}
\newcommand{\PfKTwoCLosoLo}{+0.2}
\newcommand{\PfKTwoCP}{0.27}
\newcommand{\PfKTwoCSent}{+1.0}
\newcommand{\PfKTwoCSentP}{0.27}
\newcommand{\PfKTwoCZo}{+0.3}
\newcommand{\PfKTwoSClean}{$-$10.4}
\newcommand{\PfKTwoSFl}{$-$8.2}
\newcommand{\PfKTwoSLosoHi}{$-$6.7}
\newcommand{\PfKTwoSLosoLo}{$-$12.4}
\newcommand{\PfKTwoSP}{0.98}
\newcommand{\PfKTwoSSent}{$-$9.4}
\newcommand{\PfKTwoSSentP}{0.98}
\newcommand{\PfKTwoSZo}{$-$10.0}
\newcommand{\PfMdeBaseLow}{0.075}
\newcommand{\PfMdeSerLow}{70}
\newcommand{\PfMdeSerMid}{20}
\newcommand{\PfOppZeroth}{54}
\newcommand{\PfSeedRateHiKThreeC}{+1.72}
\newcommand{\PfSeedRateLoKThreeC}{$-$1.39}
\newcommand{\PfTuneAux}{6}
\newcommand{\PfTuneFz}{3}
\newcommand{\PfTuneStd}{4}
\newcommand{\PhIxMeanWLarge}{0.61}
\newcommand{\PhIxMeanWSmall}{0.61}
\newcommand{\PhIxMeanWTurbo}{0.66}
\newcommand{\PlKOneC}{+0.7}
\newcommand{\PlKOneCHi}{+2.3}
\newcommand{\PlKOneCLo}{$-$1.0}
\newcommand{\PlKOneS}{$-$1.1}
\newcommand{\PlKOneSHi}{+1.8}
\newcommand{\PlKOneSLo}{$-$4.0}
\newcommand{\PlKThreeC}{+0.0}
\newcommand{\PlKThreeCHi}{+1.6}
\newcommand{\PlKThreeCLo}{$-$1.6}
\newcommand{\PlKThreeS}{$-$0.6}
\newcommand{\PlKThreeSHi}{+1.7}
\newcommand{\PlKThreeSLo}{$-$2.9}
\newcommand{\PlKTwoC}{+0.4}
\newcommand{\PlKTwoCHi}{+4.5}
\newcommand{\PlKTwoCLo}{$-$3.7}
\newcommand{\PlKTwoS}{$-$5.0}
\newcommand{\PlKTwoSHi}{+2.9}
\newcommand{\PlKTwoSLo}{$-$13.3}
\newcommand{\PmAuxOneAcc}{0.94}
\newcommand{\PmAuxOneCe}{0.16}
\newcommand{\PmAuxOneMaj}{0.86}
\newcommand{\PmAuxOnePrior}{0.49}
\newcommand{\PmAuxTenAcc}{0.94}
\newcommand{\PmAuxTenCe}{0.17}
\newcommand{\PmAuxTenMaj}{0.86}
\newcommand{\PmAuxTenPrior}{0.49}
\newcommand{\PmShufOneAcc}{0.88}
\newcommand{\PmShufOneCe}{0.45}
\newcommand{\PmShufOneMaj}{0.88}
\newcommand{\PmShufOnePrior}{0.45}
\newcommand{\PmShufTenCe}{0.45}
\newcommand{\PmShufTenPrior}{0.45}
\newcommand{\PqAffItems}{53}
\newcommand{\PqBndTotSmall}{671}
\newcommand{\PqBndUndefLarge}{651}
\newcommand{\PqBndUndefSmall}{613}
\newcommand{\PqBndUndefTurbo}{634}
\newcommand{\PqDiffLS}{$-$0.01}
\newcommand{\PqDiffLSHi}{+0.03}
\newcommand{\PqDiffLSLo}{$-$0.05}
\newcommand{\PqDiffTL}{+0.05}
\newcommand{\PqDiffTLHi}{+0.10}
\newcommand{\PqDiffTLLo}{+0.01}
\newcommand{\PqDlLarge}{2.29}
\newcommand{\PqDlSmall}{0.46}
\newcommand{\PqDlTurbo}{2.45}
\newcommand{\PqExFzFD}{1}
\newcommand{\PqExFzZD}{14}
\newcommand{\PqExFzZT}{68}
\newcommand{\PqExKeptFD}{1,074}
\newcommand{\PqExKeptZD}{948}
\newcommand{\PqExKeptZT}{4,421}
\newcommand{\PqExLtFD}{0}
\newcommand{\PqExLtZD}{7}
\newcommand{\PqExLtZT}{84}
\newcommand{\PqExRsFD}{420}
\newcommand{\PqExRsZD}{70}
\newcommand{\PqExRsZT}{560}
\newcommand{\PqExVdFD}{13}
\newcommand{\PqExVdZD}{19}
\newcommand{\PqExVdZT}{109}
\newcommand{\PqExVotFD}{67}
\newcommand{\PqExVotZD}{62}
\newcommand{\PqExVotZT}{358}
\newcommand{\PqFlipAspLarge}{17}
\newcommand{\PqFlipAspSmall}{38}
\newcommand{\PqFlipAspTurbo}{25}
\newcommand{\PqFlipLenLarge}{7}
\newcommand{\PqFlipLenSmall}{21}
\newcommand{\PqFlipLenTurbo}{8}
\newcommand{\PqFtB}{2,000}
\newcommand{\PqFtLinkP}{0.0005}
\newcommand{\PqIcAspLarge}{6.1}
\newcommand{\PqIcAspSmall}{4.0}
\newcommand{\PqIcAspTurbo}{6.6}
\newcommand{\PqIcLenLarge}{$-$12.2}
\newcommand{\PqIcLenSmall}{$-$10.0}
\newcommand{\PqIcLenTurbo}{$-$11.6}
\newcommand{\PqItemFailFD}{12}
\newcommand{\PqItemFailZD}{2}
\newcommand{\PqItemFailZT}{16}
\newcommand{\PqItemNFD}{45}
\newcommand{\PqItemNZD}{32}
\newcommand{\PqItemNZT}{160}
\newcommand{\PqKeptFzM}{1,092}
\newcommand{\PqKeptFzZ}{1,381}
\newcommand{\PqMeanVot}{63.4}
\newcommand{\PqOverlap}{1,960}
\newcommand{\PqRemFz}{7}
\newcommand{\PqRemN}{237}
\newcommand{\PqRemVot}{13}
\newcommand{\PqRhoFLarge}{$-$0.17}
\newcommand{\PqRhoFPLarge}{0.038}
\newcommand{\PqRhoFPSmall}{0.442}
\newcommand{\PqRhoFPTurbo}{0.008}
\newcommand{\PqRhoFSmall}{$-$0.07}
\newcommand{\PqRhoFTurbo}{$-$0.22}
\newcommand{\PqRhoVLarge}{0.12}
\newcommand{\PqRhoVSmall}{$-$0.05}
\newcommand{\PqRhoVTurbo}{$-$0.12}
\newcommand{\PqSatCenLarge}{0.69}
\newcommand{\PqSatCenSmall}{0.69}
\newcommand{\PqSatCenTurbo}{0.73}
\newcommand{\PqSatGlmLarge}{0.63}
\newcommand{\PqSatGlmSmall}{0.59}
\newcommand{\PqSatGlmTurbo}{0.60}
\newcommand{\PqSatShareLarge}{89}
\newcommand{\PqSatShareSmall}{79}
\newcommand{\PqStimAll}{8,295}

\newcommand{\PtAuc}{0.594}
\newcommand{\PtAucNoSpk}{0.772}
\newcommand{\PtAucUnstrat}{0.640}
\newcommand{\PtErrNoSpk}{2}
\newcommand{\PtLosoHi}{0.772}
\newcommand{\PtLosoLo}{0.542}
\newcommand{\PtPower}{0.23}
\newcommand{\PtQfAcc}{0.71}
\newcommand{\PtQfBal}{0.48}
\newcommand{\PtQfRecAsp}{0.48}
\newcommand{\PtQfRecFor}{0.002}
\newcommand{\PtQfRecLen}{0.94}
\newcommand{\PtQsMed}{0.28}
\newcommand{\PtQsN}{6}
\newcommand{\PtRecMajWl}{0.43}
\newcommand{\PtRecMajWlt}{0.40}
\newcommand{\PtRecWl}{0.43}
\newcommand{\PtRecWlt}{0.20}
\newcommand{\PtSpkErr}{5}
\newcommand{\PtUnionAuc}{0.652}
\newcommand{\PtUnionErr}{9}
\newcommand{\PtUnionP}{0.062}
\newcommand{\PtWltAuc}{0.699}
\newcommand{\PtWltErr}{5}
\newcommand{\PqItemsZT}{100}
\newcommand{\PfSurfAux}{0.539}
\newcommand{\PfSurfFz}{0.578}
\newcommand{\PfSurfShuf}{0.531}
\newcommand{\PfSurfStd}{0.532}
\newcommand{\PfSurfZs}{0.524}
\newcommand{\PoolUtts}{13,136}
\newcommand{\PoolSpk}{82}
\newcommand{\PoolHours}{30.5}
\newcommand{\PoolSents}{2,372}
\newcommand{\PoolReadings}{5.54}
\newcommand{\RqOneAspN}{57}
\newcommand{\RqOneAspOpp}{8,656}
\newcommand{\RqOneAspRate}{0.66}
\newcommand{\RqOneLenN}{48}
\newcommand{\RqOneLenOpp}{62,944}
\newcommand{\RqOneLenRate}{0.08}
\newcommand{\RqOneForN}{52}
\newcommand{\RqOneForOpp}{2,400}
\newcommand{\RqOneForRate}{2.17}
\newcommand{\RqOneForSurfRatio}{4.6}
\newcommand{\RqOneForSurfN}{45}
\newcommand{\RqOneForSurfOpp}{10,956}
\newcommand{\RqOneForSurfRate}{0.41}
\newcommand{\RqOneInitN}{64}
\newcommand{\RqOneInitOpp}{29,804}
\newcommand{\RqOneMedN}{93}
\newcommand{\RqOneMedOpp}{44,196}
\newcommand{\RqOnePosRate}{0.21}
\newcommand{\RqOneDirLen}{101}
\newcommand{\RqOneDirAspLen}{54}
\newcommand{\RqOneDirForLen}{47}
\newcommand{\FtZeroShotCer}{18.67}
\newcommand{\FtStdCer}{17.20}
\newcommand{\TabOneShareLoWlThreeClean}{0.24}
\newcommand{\TabOneOppLoWlThreeClean}{0.05}
\newcommand{\TabOneOppHiWlThreeClean}{0.17}
\newcommand{\TabOneShareLoWlThreeNoisy}{0.57}
\newcommand{\TabOneOppLoWlThreeNoisy}{0.16}
\newcommand{\TabOneOppHiWlThreeNoisy}{0.35}
\newcommand{\TabOneShareLoWlThreeTurboClean}{0.48}
\newcommand{\TabOneOppLoWlThreeTurboClean}{0.07}
\newcommand{\TabOneOppHiWlThreeTurboClean}{0.17}
\newcommand{\TabOneShareLoWlThreeTurboNoisy}{0.76}
\newcommand{\TabOneOppLoWlThreeTurboNoisy}{0.24}
\newcommand{\TabOneOppHiWlThreeTurboNoisy}{0.44}
\newcommand{\TabTwoCerRandRateStrong}{8.82}
\newcommand{\TabTwoCerRandCostStrong}{8.47}
\newcommand{\TabTwoCostRuleJudgeTotalStrong}{3.93}
\newcommand{\TabTwoCerNoneStrong}{9.80}
\newcommand{\TabTwoCerFullStrong}{8.14}
\newcommand{\TabTwoCostFullGeminiStrong}{4.96}
\newcommand{\TabTwoCostRandGeminiStrong}{2.86}
\newcommand{\TabTwoCerLogprobStrong}{8.40}
\newcommand{\TabTwoCostLogprobGeminiStrong}{3.52}
\newcommand{\TabTwoCerJudgeStrong}{8.23}
\newcommand{\TabTwoCostJudgeGeminiStrong}{3.68}
\newcommand{\TabTwoCostJudgeJevStrong}{0.36}
\newcommand{\TabTwoCerRuleJudgeStrong}{8.23}
\newcommand{\TabTwoCostRuleJudgeGeminiStrong}{3.56}
\newcommand{\TabTwoCostRuleJudgeJevStrong}{0.36}
\newcommand{\TabTwoCerRandRateCheap}{9.61}
\newcommand{\TabTwoCerRandCostCheap}{9.48}
\newcommand{\TabTwoCostRuleJudgeTotalCheap}{0.65}
\newcommand{\TabTwoCerNoneCheap}{9.80}
\newcommand{\TabTwoCerFullCheap}{9.48}
\newcommand{\TabTwoCostFullGeminiCheap}{0.47}
\newcommand{\TabTwoCostRandGeminiCheap}{0.27}
\newcommand{\TabTwoCerLogprobCheap}{9.48}
\newcommand{\TabTwoCostLogprobGeminiCheap}{0.28}
\newcommand{\TabTwoCerJudgeCheap}{9.45}
\newcommand{\TabTwoCostJudgeGeminiCheap}{0.28}
\newcommand{\TabTwoCostJudgeJevCheap}{0.36}
\newcommand{\TabTwoCerRuleJudgeCheap}{9.49}
\newcommand{\TabTwoCostRuleJudgeGeminiCheap}{0.29}
\newcommand{\TabTwoCostRuleJudgeJevCheap}{0.36}
\newcommand{\TabTwoNUtts}{3,356}
\newcommand{\TabTwoCallRate}{57.5}
\newcommand{\TabThreeVotSmall}{0.56}
\newcommand{\TabThreeVotLoSmall}{0.49}
\newcommand{\TabThreeVotHiSmall}{0.64}
\newcommand{\TabThreeFzSmall}{0.90}
\newcommand{\TabThreeFzLoSmall}{0.82}
\newcommand{\TabThreeFzHiSmall}{0.98}
\newcommand{\TabThreeVotLarge}{0.46}
\newcommand{\TabThreeVotLoLarge}{0.38}
\newcommand{\TabThreeVotHiLarge}{0.54}
\newcommand{\TabThreeFzLarge}{0.71}
\newcommand{\TabThreeFzLoLarge}{0.64}
\newcommand{\TabThreeFzHiLarge}{0.80}
\newcommand{\TabThreeVotTurbo}{0.37}
\newcommand{\TabThreeVotLoTurbo}{0.28}
\newcommand{\TabThreeVotHiTurbo}{0.45}
\newcommand{\TabThreeFzTurbo}{0.72}
\newcommand{\TabThreeFzLoTurbo}{0.62}
\newcommand{\TabThreeFzHiTurbo}{0.82}
\newcommand{\TabFourDecOneWlThreeClean}{$-$0.10}
\newcommand{\TabFourDecOneLoWlThreeClean}{$-$0.19}
\newcommand{\TabFourDecOneHiWlThreeClean}{+0.02}
\newcommand{\TabFourDecTwoWlThreeClean}{$-$0.04}
\newcommand{\TabFourDecTwoLoWlThreeClean}{$-$0.15}
\newcommand{\TabFourDecTwoHiWlThreeClean}{+0.06}
\newcommand{\TabFourDecOneWlThreeNoisy}{+0.00}
\newcommand{\TabFourDecOneLoWlThreeNoisy}{$-$0.15}
\newcommand{\TabFourDecOneHiWlThreeNoisy}{+0.18}
\newcommand{\TabFourDecTwoWlThreeNoisy}{+0.04}
\newcommand{\TabFourDecTwoLoWlThreeNoisy}{$-$0.06}
\newcommand{\TabFourDecTwoHiWlThreeNoisy}{+0.16}
\newcommand{\TabFourDecOneWlThreeTurboClean}{$-$0.02}
\newcommand{\TabFourDecOneLoWlThreeTurboClean}{$-$0.11}
\newcommand{\TabFourDecOneHiWlThreeTurboClean}{+0.08}
\newcommand{\TabFourDecTwoWlThreeTurboClean}{$-$0.07}
\newcommand{\TabFourDecTwoLoWlThreeTurboClean}{$-$0.16}
\newcommand{\TabFourDecTwoHiWlThreeTurboClean}{+0.01}
\newcommand{\TabFourDecOneWlThreeTurboNoisy}{+0.05}
\newcommand{\TabFourDecOneLoWlThreeTurboNoisy}{$-$0.12}
\newcommand{\TabFourDecOneHiWlThreeTurboNoisy}{+0.21}
\newcommand{\TabFourDecTwoWlThreeTurboNoisy}{+0.12}
\newcommand{\TabFourDecTwoLoWlThreeTurboNoisy}{+0.01}
\newcommand{\TabFourDecTwoHiWlThreeTurboNoisy}{+0.22}

%% file: sec/02_background.tex
\section{Background}
\label{sec:background}

\subsection{The Korean lenis--aspirated--fortis contrast}
\label{sec:bg-phonetics}

Korean has lenis (\kr{ㄱ} \ipa{/k/} \rom{k}), aspirated (\kr{ㅋ} \ipa{/kʰ/} \rom{kh}), and fortis (\kr{ㄲ} \ipa{/k͈/} \rom{kk}) stops and affricates.
Word-initially all three are voiceless, so the contrast is laryngeal and not one of voicing \citep{cho2002acoustic,lisker1964cross}.
Lenis stops are voiced between voiced sounds, and phrase-medially VOT, including voicing during closure, separates lenis from aspirated stops \citep{choi2020apparent}.

In phrase-initial position the cues have been changing.
The VOT difference between lenis and aspirated stops has decreased, in some speakers to complete overlap, while words beginning with a lenis stop have a lower F0 \citep{silva2006acoustic,kang2014vot}.
In an apparent-time corpus study, the primary cue shifts from VOT to F0 \citep{bang2018emergence}; under focus, the reduced role of VOT is led by young female speakers \citep{choi2020apparent}.
Heritage speakers in Toronto show the same VOT change \citep{kang2016vot}.
Perception shows the same shift.
Seoul listeners rely primarily on F0 for lenis responses, and listeners of Kyungsang Korean, a dialect with lexical pitch, give F0 less weight in both lenis and aspirated responses \citep{lee2013speakers}.
In 21 young Seoul listeners, F0 best separated lenis from aspirated responses, with VOT and closure duration as secondary cues \citep{schertz2015individual}.
Because the models and scales differ, we compare only the order of the cue weights with these results (\cref{sec:rq3}).

\subsection{Phonetic knowledge in large recognizers}
\label{sec:bg-models}

Self-supervised speech models acquire phonetic information without phonetic labels.
Their representations correlate with articulatory trajectories \citep{cho2023evidence}, encode lexical tone and stress most strongly in the middle layers \citep{delafuente2024layer}, and separate word-initial stop contrasts, including aspiration, in early layers \citep{martin2023probing}; their representational spaces have also been compared with the perceptual spaces of listeners \citep{millet2022self}.
These studies probe internal representations.
Phonetic categorization experiments have also been run on neural models, each with a single continuum: on an /l/--/r/ continuum, wav2vec 2.0 models showed a phonotactic bias like that of listeners \citep{deheerkloots2024human}, and the free transcriptions of whisper-small on an English VOT continuum depended on the voicing of the source token as well as on the manipulated VOT \citep{jang2026testing}.
We measure the output preferences of a supervised recognizer on a grid of two cues.

Knowledge has been injected into recognizers in two ways.
Through the output unit, Korean models with syllable or sub-word units outperformed models with jamo (letter) units \citep{wang2020korean,kim2022kwav2vec}.
Through additional training signals, articulatory auxiliary tasks and attribute constraints improved recognition, most when target data were scarce \citep{attia2025articulatory,lee2023embedding,li2020universal}; for example, an articulatory auxiliary task reduced the word error rate by more than 25\% relative in low-resource LibriSpeech settings \citep{attia2025articulatory}.
Pitch and probability-of-voicing features improved recognition of tonal and non-tonal languages \citep{ghahremani2014pitch}.
Our auxiliary head and F0 adapter (\cref{sec:rq4}) follow the second route.
In spontaneous Korean speech, 23--41\% of Whisper's coda errors were phonologically motivated \citep{yoon2026whisper}.

\subsection{F0 in the input representation}
\label{sec:bg-frequency}

Whisper takes a log-magnitude Mel spectrogram and outputs text tokens \citep{radford2023robust}; the released configurations specify 80 Mel channels for whisper-small and 128 for large-v3 and large-v3-turbo.
The Mel scale follows perceived pitch \citep{stevens1937scale} and sets the spacing of the frequency channels; F0 appears in the spectrogram as the lowest harmonic and as the spacing of the harmonics.
The 300--3400~Hz speech window, used for example as the band of strict speech transparency for passive hearing protectors \citep{hwang2026causal}, excludes the fundamental of most adult voices; F0 then remains only in the spacing of the harmonics.
Whisper's spectrogram includes the fundamental, and the model receives F0 only through the spectrogram.
\Cref{sec:rq3} measures how much weight the models give F0 in the lenis--aspirated choice, and \cref{sec:rq4} tests whether an F0 input helps.

%% file: sec/03_data.tex
\section{Data and measurement}
\label{sec:data}

\subsection{Corpora and test set}
\label{sec:data-corpora}

We use two public Korean corpora.
Zeroth-Korean \citep{zeroth2018openslr} has 51.6 hours of training speech (22,263 utterances, 105 speakers, 3,000 sentences) and 1.2 hours of test speech (457 utterances, 10 speakers), under CC BY 4.0.
FLEURS \citep{conneau2022fleurs} provides Korean translations of FLoRes-101 sentences, which come from English Wikipedia; the LLMs of \cref{sec:rq2} may have seen them in training.
The test set consists of the \ZerothTestUtts{} Zeroth-Korean and \FleursTestUtts{} FLEURS test utterances.

Zeroth-Korean reuses its prompt sentences across speakers: \ZerothTestOverlap{} of the \ZerothTestUtts{} test utterances have a sentence that also occurs in the training portion.
Before fine-tuning (\cref{sec:rq4}), we therefore removed \TrainExcludedN{} training utterances: all utterances with a test sentence, those of development speakers and sentences, and those used to build the babble noise.
The remaining pool has \PoolUtts{} utterances from \PoolSpk{} speakers (\PoolHours{} hours) and \PoolSents{} distinct sentences, each read \PoolReadings{} times on average.
No FLEURS test sentence occurs in the Zeroth-Korean training portion.
Development data are FLEURS development utterances and Zeroth-Korean training utterances outside the test speakers and sentences; all tuning and selection used development data only.

Each test utterance is recognized in four layers: two engines (large-v3, large-v3-turbo) crossed with two audio conditions (clean; babble at a signal-to-noise ratio of 5~dB over speech frames).
An utterance-layer is one utterance in one layer.
Each babble mix overlays four Zeroth-Korean training speakers whose texts share no exact match or character 8-gram with any development or test reference.

\subsection{Recognition, correction, and scoring}
\label{sec:data-systems}
\label{sec:data-scoring}

The engines are the MLX conversions of Whisper large-v3 and large-v3-turbo \citep{radford2023robust}, with greedy decoding at temperature zero, no fallback or rejection thresholds, no conditioning on previous text, and the language set to Korean; \cref{sec:rq2} reports the effect of other settings.
RQ3 and RQ4 also use whisper-small.
The text-only correctors are \texttt{\ModelStrong} (low thinking level; the stronger corrector) and \texttt{\ModelCheap} (the cheaper corrector), at temperature zero, and the judge model is \texttt{\ModelJudge}; all calls were made on \CallDate.

References and outputs are normalized by one function: Unicode NFC, lower-casing of Latin letters, removal of punctuation and symbols except a period or comma between digits, and collapsing of whitespace with leading and trailing whitespace removed.
The last step matters, because Whisper writes a leading space before almost every transcript (\cref{app:earlier}).
CER is the total Levenshtein distance divided by the total number of reference characters, spaces included.

\subsection{Alignment and acoustic measurement}
\label{sec:data-acoustic}

We aligned the clean audio with the Montreal Forced Aligner \citep{mcauliffe2017montreal} and its Korean model and dictionary, and took every stop or affricate onset before a vowel as a token, labelled lenis, aspirated, or fortis by its surface pronunciation.
Babble contains the F0 of other talkers, so only clean audio was measured.
The development and training measurement set has \MeasDevTrainUtts{} utterances from \AgreeDevSpeakers{} speakers; the test set has \MeasTestTokens{} tokens from the Zeroth-Korean test speakers (FLEURS has no speaker labels, which F0 normalization requires).

VOT is the interval from the release to the onset of voicing.
Our main measurer detects both from band energies and periodicity and does not measure voicing lead, so a token voiced through the closure gets a VOT near 0~ms (\cref{app:measurement}).
The second measurer is AutoVOT \citep{sonderegger2012automatic}, which measures the VOT of voiceless stops.
F0 is the median over 10--30~ms after voicing onset, measured with Parselmouth \citep{jadoul2018parselmouth,boersma2021praat}, converted to semitones re 100~Hz, and standardized within speaker by the mean and standard deviation of vowel-midpoint F0.

No human labels were used; we checked the measurements in two automatic ways.
First, the two measurers agreed with a mean absolute difference of \AgreeDevMae~ms and a Pearson correlation of \AgreeDevR{} on \AgreeDevN{} development and training tokens (\AgreeTestMae~ms and \AgreeTestR{} on \AgreeTestN{} test tokens); the 95\% limits of agreement ran from \AgreeLoaLo{} to \AgreeLoaHi~ms (\cref{fig:validity}a), a span about three times the VOT standard deviation that scales the cue weights of \cref{sec:rq3} (\VotScaleSD~ms).
Second, the measurements reproduced four patterns reported in the phonetic literature: after a pause, shorter VOT for fortis than lenis stops, overlapping VOT for lenis and aspirated stops, and separation of lenis and aspirated stops by onset F0; and closure voicing of lenis stops between voiced sounds.
All four held on the development and training set, and three held on the test set, where the shorter fortis VOT held with AutoVOT but only partly with the main measurer.

\subsection{Statistics and analysis status}
\label{sec:data-stats}

Unless stated otherwise, confidence intervals (CIs) come from a percentile bootstrap \citep{bisani2004bootstrap} that resamples \ClusterN{} clusters, the Zeroth-Korean test speakers and the FLEURS sentence groups, without stratifying by corpus, so that the utterances of one speaker are resampled together.
Differences are condition minus comparator; for RQ4, relative reductions are positive when the knowledge condition has fewer errors.
The three cue-weight tests of RQ3 are Holm-adjusted \citep{holm1979simple}, and the six RQ4 hypotheses form a family tested with a weighted graphical procedure \citep{bretz2009graphical} at a family-wise level of 0.05.
Each result is confirmatory (plan committed before the test-set evaluation), secondary (defined before the evaluation, no decision), post hoc (defined after the relevant outputs were seen), or descriptive.
Captions give the status, and \cref{tab:status} in \cref{app:plans} lists the status of every result and the test-set values seen before the plans were committed.

%% file: sec/04_rq1.tex
\section{RQ1: How often does Whisper confuse the three categories?}
\label{sec:rq1}

We aligned each uncorrected transcript with its reference syllable by syllable and counted a series confusion when the onset of a syllable was replaced by another member of its lenis--aspirated--fortis series with the vowel unchanged, for example \kr{달} \ipa{/tal/} \rom{tal} `moon' written for \kr{탈} \ipa{/tʰal/} \rom{thal} `mask'.
Each confusion was also labelled with the surface pronunciation of the reference, which accounts for tensification and other alternations.
We report the share of all character edits in the CER alignment and the rate per opportunity, that is, per onset of the series in the reference spelling (\cref{tab:rq1}).
Before the test-set evaluation, we fixed a decision rule: if the share stayed below 2\% in every layer, correcting these confusions would lower CER by less than 2\% of its value, and the study would centre on RQ3 (\cref{app:plans} lists the test values seen before the rule was fixed).

\input{tables_v2/t1_rq1}

\begin{figure*}[t]
\centering
\includegraphics[width=\textwidth]{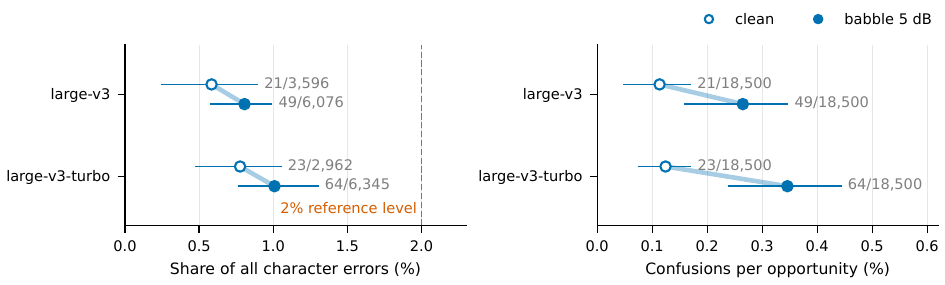}
\caption{Series confusions on the test set: share of all character errors (left) and confusions per reference onset of the series (right), with 95\% CIs over \ClusterN{} clusters. The vertical line marks the 2\% level of the decision rule. Status: secondary.}
\label{fig:rq1}
\end{figure*}

Series confusions were rare (\cref{fig:rq1}).
Their share ranged from \RqOneShareWlThreeClean\% (large-v3, clean) to \RqOneShareWlThreeTurboNoisy\% (large-v3-turbo, babble), with no upper confidence limit above \RqOneShareHiWlThreeTurboNoisy\%, and \RqOneOppWlThreeClean--\RqOneOppWlThreeTurboNoisy\% of series onsets were confused.
Both rates were higher in babble than in clean audio for both engines; we did not estimate these differences.
Correcting every series confusion would lower CER by \RqOneCeilingWlThreeClean--\RqOneCeilingWlThreeTurboNoisy{} percentage points.
Coda substitutions, the target of the second RQ4 metric, were more frequent in every layer (\RqOneCodaSubWlThreeClean--\RqOneCodaSubWlThreeTurboNoisy\% of character errors; post hoc).
By the decision rule, RQ3 is the centre of the study, and RQ4 uses targeted error rates instead of CER.

The confusions concentrated on the two less frequent categories.
Pooled over layers, aspirated onsets were confused in \RqOneAspN{} of \RqOneAspOpp{} opportunities (\RqOneAspRate\%) and lenis onsets in \RqOneLenN{} of \RqOneLenOpp{} (\RqOneLenRate\%), and the aspirated rate was higher in every layer.
Fortis onsets had a spelling-based rate of \RqOneForRate\% (\RqOneForN{} of \RqOneForOpp); tensification makes the surface fortis category \RqOneForSurfRatio{} times larger than the spelled one, and per surface opportunity, counting only confusions that also change the surface onset, the rate was \RqOneForSurfRate\% (\RqOneForSurfN{} of \RqOneForSurfOpp).
Word-initial and word-medial onsets were confused at nearly the same rate (\RqOneInitN{} of \RqOneInitOpp{} and \RqOneMedN{} of \RqOneMedOpp; \RqOnePosRate\% each); phrase-initial onsets, where the F0 cue operates, were not counted separately.
Of the \RqTwoSerTotal{} confusions, \RqOneDirLen{} wrote a lenis onset, including \RqOneDirAspLen{} of the \RqOneAspN{} aspirated and \RqOneDirForLen{} of the \RqOneForN{} fortis confusions (post hoc), so the errors moved toward the most frequent category.

%% file: tables_v2/t1_rq1.tex
\begin{table*}[t]
\centering\small
\setlength{\tabcolsep}{4pt}
\begin{tabular}{llrrrrr}
\toprule
Engine & Audio & Confusions / errors & Share (\%) & Per opportunity (\%) & Coda subst.\ (\%) & Ceiling (pp) \\
\midrule
large-v3 & clean & \RqOneConfNWlThreeClean{} / \RqOneCharErrNWlThreeClean & \RqOneShareWlThreeClean{} [\TabOneShareLoWlThreeClean, \RqOneShareHiWlThreeClean] & \RqOneOppWlThreeClean{} [\TabOneOppLoWlThreeClean, \TabOneOppHiWlThreeClean] & \RqOneCodaSubWlThreeClean & \RqOneCeilingWlThreeClean \\
large-v3 & babble & \RqOneConfNWlThreeNoisy{} / \RqOneCharErrNWlThreeNoisy & \RqOneShareWlThreeNoisy{} [\TabOneShareLoWlThreeNoisy, \RqOneShareHiWlThreeNoisy] & \RqOneOppWlThreeNoisy{} [\TabOneOppLoWlThreeNoisy, \TabOneOppHiWlThreeNoisy] & \RqOneCodaSubWlThreeNoisy & \RqOneCeilingWlThreeNoisy \\
large-v3-turbo & clean & \RqOneConfNWlThreeTurboClean{} / \RqOneCharErrNWlThreeTurboClean & \RqOneShareWlThreeTurboClean{} [\TabOneShareLoWlThreeTurboClean, \RqOneShareHiWlThreeTurboClean] & \RqOneOppWlThreeTurboClean{} [\TabOneOppLoWlThreeTurboClean, \TabOneOppHiWlThreeTurboClean] & \RqOneCodaSubWlThreeTurboClean & \RqOneCeilingWlThreeTurboClean \\
large-v3-turbo & babble & \RqOneConfNWlThreeTurboNoisy{} / \RqOneCharErrNWlThreeTurboNoisy & \RqOneShareWlThreeTurboNoisy{} [\TabOneShareLoWlThreeTurboNoisy, \RqOneShareHiWlThreeTurboNoisy] & \RqOneOppWlThreeTurboNoisy{} [\TabOneOppLoWlThreeTurboNoisy, \TabOneOppHiWlThreeTurboNoisy] & \RqOneCodaSubWlThreeTurboNoisy & \RqOneCeilingWlThreeTurboNoisy \\
\bottomrule
\end{tabular}
\caption{Lenis--aspirated--fortis series confusions in Whisper output on the test set (\ZerothTestUtts{} Zeroth-Korean and \FleursTestUtts{} FLEURS utterances per layer). A series confusion is an onset replaced by another member of the same series with the vowel unchanged. Share: confusions divided by all character edits of the CER alignment. Per opportunity: confusions divided by reference onsets of the series. Coda subst.: coda substitutions (both sides have a coda with a different representative sound) as a share of character edits. Ceiling: CER reduction if every series confusion were corrected. Brackets: 95\% CIs over \ClusterN{} clusters. Status: secondary, except coda substitutions (post hoc).}
\label{tab:rq1}
\end{table*}

%% file: sec/05_rq2.tex
\section{RQ2: What does text-only correction fix?}
\label{sec:rq2}

A text-only corrector can repair a series confusion only when the wrong output is implausible as text.
We measured this in a correction experiment on the same test set, run with its own analysis plan before the other analyses of this paper (\cref{app:earlier}).
Apart from the count of fixed confusions (secondary), the analyses below were defined after the test CERs of that experiment were known and are post hoc (\cref{tab:status}).
An LLM corrector received each transcript with a fixed prompt (\cref{app:prompts}) and returned a corrected transcript.
Full correction sent every utterance-layer to the corrector; the routed conditions sent \TabTwoCallRate\% of them, ranked by Whisper's token log-probabilities (log-prob routing), by the scores of a judge model (judge routing), or by the judge scores combined with a numeral-and-unit rule flag (rule-plus-judge routing).
LLM correction of recognizer output \citep{yang2023generative,chen2023hyporadise,ma2025asr}, cost-aware routing \citep{ong2025routellm,chen2024frugalgpt,aggarwal2024automix}, and judge-based escalation \citep{jung2025trust,li2026jev,dorosario2026jev} have been studied before; here the experiment measures what text alone can repair.

\paragraph{Series confusions.}
Full correction with the stronger corrector fixed \RqTwoSerFixedFullStrong{} of the \RqTwoSerTotal{} series confusions and introduced \RqTwoSerNewFullStrong{} (net \RqTwoSerNetFullStrong); the cheaper corrector fixed \RqTwoSerFixedFullCheap{} and introduced \RqTwoSerNewFullCheap{} (net \RqTwoSerNetFullCheap).
With the stronger corrector, \RqTwoNonwordFixed{} of \RqTwoNonwordN{} confusions that the Kiwi analyzer \citep{lee2026kiwi} classified as producing a non-word were fixed, against \RqTwoRealFixed{} of \RqTwoRealN{} that produced a real word; of the remaining \RqTwoUnclassN, \RqTwoNumPropN{} were numerals or proper nouns (\RqTwoNumPropFixed{} fixed) and \RqTwoParticleN{} a particle.
A real-word confusion yields a valid word, so only the sentence context can expose it; these were the largest group.
The judge model was asked whether a word appeared to be a similar-sounding real word, the question closest to these confusions, but the routers did not use that question (\cref{app:prompts}).

\begin{figure*}[t]
\centering
\includegraphics[width=\textwidth]{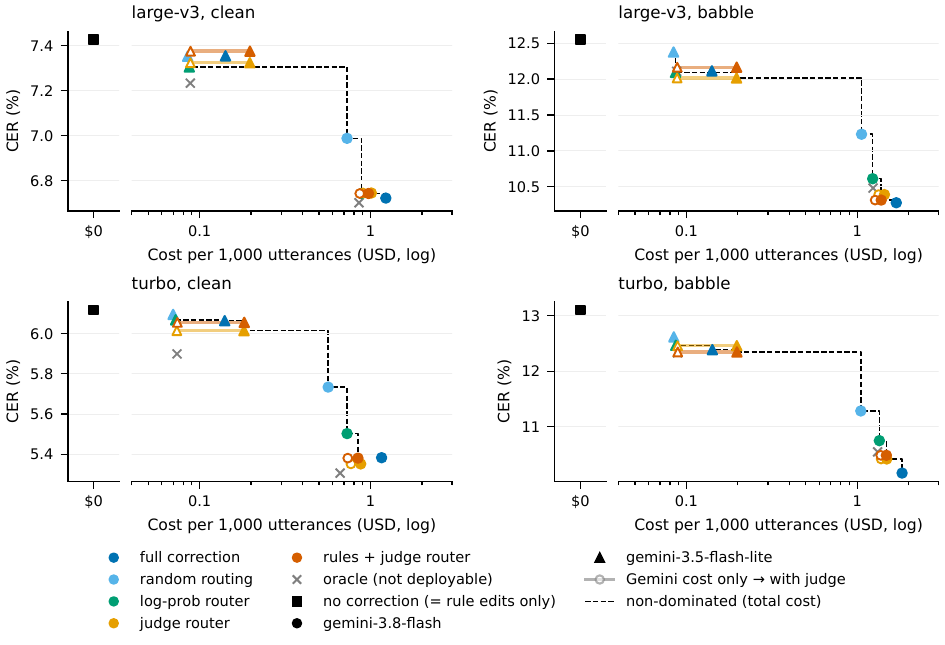}
\caption{Test CER against total API cost per 1,000 utterances in each layer. Open markers: corrector cost only; filled markers: cost including judge calls. The error-count oracle ranks utterances by their true number of errors and is not deployable. Status: descriptive.}
\label{fig:rq2}
\end{figure*}

\paragraph{Cost.}
With the stronger corrector, the CER difference between rule-plus-judge routing and random routing was \RqTwoRateMatchedDiff{} percentage points at the same call rate and \RqTwoCostMatchedDiff{} [\RqTwoCostMatchedLo, \RqTwoCostMatchedHi] at the same total cost, judge calls included.
Full correction had the lowest CER, \TabTwoCerFullStrong\% against \TabTwoCerRuleJudgeStrong\%, at a higher cost (no interval was computed for this gap; \cref{tab:rq2}).
With the cheaper corrector, judge calls made up \RqTwoJevShareCheap\% of the cost of rule-plus-judge routing, its CER difference from log-prob routing was \RqTwoLogprobDiffCheap{} percentage points [\RqTwoLogprobLoCheap, \RqTwoLogprobHiCheap] (unrounded CERs), and log-prob routing cost \RqTwoLogprobCostDiffCheap{} USD less (\cref{fig:rq2}).

\paragraph{Trailing hallucinations and decoding.}
Whisper sometimes appended text after the end of speech, mostly with large-v3 on clean audio.
Deleting this text accounted for \TailSharePooledStrong\% of the net character edits gained by full correction with the stronger corrector (\TailSharePooledCheap\% with the cheaper one) and for \TailEditsStrongClean{} of \GainEditsStrongClean{} edits (\TailShareStrongClean\%) in the large-v3 clean layer.
Re-decoding with the library's default fallback settings, or with a voice-activity trim selected on development data, changed the pooled gain of full correction with the cheaper corrector by \DecOneGainDiff{} [\DecOneGainLo, \DecOneGainHi] and \DecTwoGainDiff{} [\DecTwoGainLo, \DecTwoGainHi] percentage points; single layers changed more (\cref{tab:decoding}).

%% file: sec/06_rq3.tex
\section{RQ3: How do Whisper models weight VOT and F0?}
\label{sec:rq3}

\subsection{Method}
\label{sec:rq3-method}

We treat each model as a listener in a forced-choice task.
Source items are word-initial lenis and aspirated stops and affricates after a pause (\PqAffItems{} of the \RqThreeItems{} confirmation items are affricates), taken from Zeroth-Korean training and development utterances and FLEURS development utterances; no test utterance is used.
In each item we changed only the target syllable.
VOT was set to seven values from 25 to 100~ms by cutting out or inserting stretches of the aspiration (or frication noise), and the F0 of the whole following vowel was shifted by $-6.5$, $-3.25$, 0, $+3.25$, or $+6.5$ semitones with pitch-synchronous resynthesis \citep{moulines1990pitch}.
Remeasured over \StimAll{} stimuli, the median absolute deviation from the target was \StimVotErr~ms for VOT and \StimFzErr{} semitones for F0; stimuli that failed the checks were excluded (\cref{app:cue}).
Items were split into a development set, used to test the pipeline, and a confirmation set of \RqThreeItems{} items (\ConfirmLenisItems{} with a lenis and \ConfirmAspItems{} with an aspirated original onset), which was scored once with \RqThreeStimuli{} stimuli per model.

For each stimulus we computed, by teacher forcing, the log-probability of the original transcript and of the transcript with only the target onset switched between lenis and aspirated (for example \kr{기} \ipa{/ki/} \rom{ki} `energy' versus \kr{키} \ipa{/kʰi/} \rom{khi} `height').
The outcome is $L = \log P(\text{aspirated spelling}) - \log P(\text{lenis spelling})$.
Because $L$ is a log-odds, we fitted it directly with a linear mixed model with item intercepts, which absorb lexical preferences such as an alternative that is not a word; the planned by-item slopes did not converge for large-v3 and large-v3-turbo, so all models were fitted with intercepts only, following the fallback order of the plan.
The cues were scaled by their pooled within-category standard deviations in post-pausal word-initial lenis and aspirated productions of the development and training set (\ScaleLenisN{} and \ScaleAspN{} tokens): \VotScaleSD~ms for VOT and \FzScaleSD{} semitones for F0.
The F0 weight is $w_{\mathrm{F0}} = |\beta_{\mathrm{F0}}|/(|\beta_{\mathrm{VOT}}| + |\beta_{\mathrm{F0}}|)$.
The confirmatory test for each model was one-sided, $w_{\mathrm{F0}} > 0.5$, Holm-adjusted over the three models, and required a positive F0 coefficient with an interval above zero.
Intervals come from 2,000 bootstrap resamples of the items, conditional on their talkers.
As a baseline, an ideal observer of the same productions has $w_{\mathrm{ideal}} = d'_{\mathrm{F0}}/(d'_{\mathrm{F0}}+d'_{\mathrm{VOT}})$, where $d'$ is the difference of the category medians over the pooled within-category standard deviation; this index measures how well each cue separates the productions.

\input{tables_v2/t3_rq3}

\subsection{Results}
\label{sec:rq3-results}

\begin{figure*}[t]
\centering
\includegraphics[width=\textwidth]{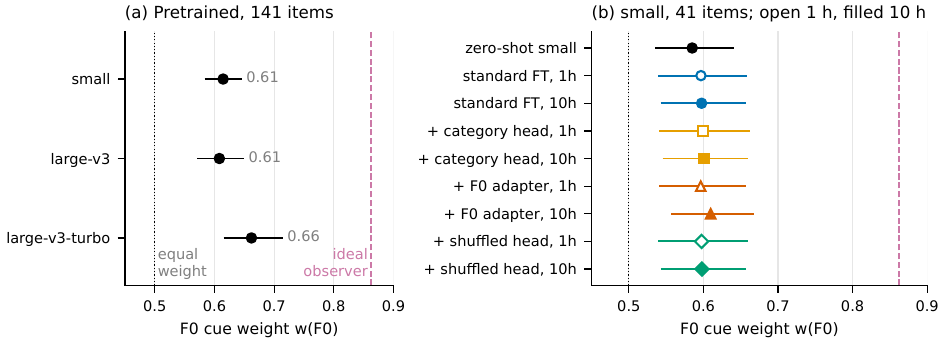}
\caption{F0 weights $w_{\mathrm{F0}}$ with 95\% CIs. (a) Pretrained models on the \RqThreeItems{} confirmation items; vertical lines mark equal weight and the ideal-observer value. (b) whisper-small before and after fine-tuning (\cref{sec:rq4}) on the items scored for the fine-tuned models; fine-tuned points are means of three seeds. Status: (a) confirmatory, (b) secondary.}
\label{fig:rq3-weights}
\end{figure*}

\begin{figure*}[t]
\centering
\includegraphics[width=\textwidth]{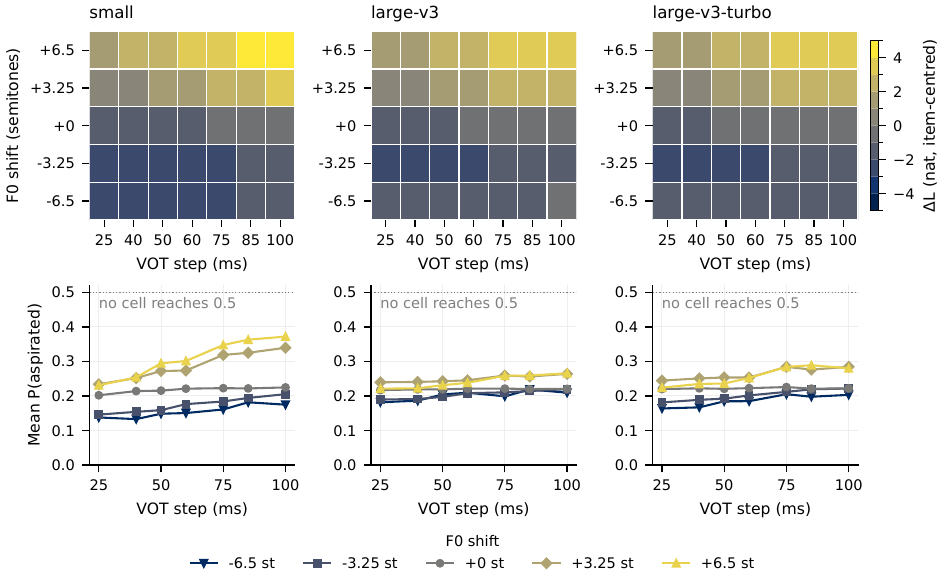}
\caption{Aspirated spelling on the confirmation stimuli, lenis-original and aspirated-original items pooled. Top: mean item-centred log-odds in each cell of the VOT $\times$ F0 grid. Bottom: mean probability against VOT for each F0 shift; no cell reaches one half because \ConfirmLenisItems{} of the \RqThreeItems{} items have a lenis original. Status: descriptive.}
\label{fig:rq3-boundary}
\end{figure*}

All three pretrained models gave F0 more weight than VOT: $w_{\mathrm{F0}}$ was \WfZeroSmall{} for small, \WfZeroLarge{} for large-v3, and \WfZeroTurbo{} for large-v3-turbo, and the test of $w_{\mathrm{F0}} > 0.5$ rejected for each model after Holm adjustment (\cref{tab:rq3,fig:rq3-weights}).
Both cue coefficients were positive in every model, with intervals above zero.
At a VOT of 60~ms, shifting F0 from $-6.5$ to $+6.5$ semitones changed the item-centred log-odds by \FzEffectSmall, \FzEffectLarge, and \FzEffectTurbo{} nats; at the original F0, moving VOT from 25 to 100~ms changed them by \VotEffectSmall, \VotEffectLarge, and \VotEffectTurbo{} nats (\cref{fig:rq3-boundary}).
In five post hoc variants, dropping the extreme VOT steps or rescaling VOT with the second measurer or with stops only, every interval stayed above 0.5 (lowest lower limit \PhDropTwoLoLarge; \cref{tab:posthoc}).
Fitted to lenis-original or aspirated-original items alone, the model gave \AmLenOnlyWLarge--\AmLenOnlyWTurbo{} and \AmAspOnlyWSmall--\AmAspOnlyWTurbo, with every interval above 0.5 (\cref{tab:amend3}).
The order of the weights agrees in direction with perception studies of Seoul listeners (\cref{sec:bg-phonetics}).
All model weights were below the ideal-observer weight of \WfZeroIdeal, a difference we did not test.

The weights describe how the cues shift a model's preference between two spellings, and the preference also depends on the item.
Because most items had a lenis original and the item intercepts were large (median \PqIcLenLarge{} log-odds for lenis items and \PqIcAspLarge{} for aspirated items in large-v3), the mean probability of the aspirated spelling stayed below one half in every cell (at most \MaxPAspSmall, \MaxPAspLarge, and \MaxPAspTurbo).
At the grid corner opposite to its original category, $L$ changed sign for \PqFlipLenSmall, \PqFlipLenLarge, and \PqFlipLenTurbo\% of lenis items and \PqFlipAspSmall, \PqFlipAspLarge, and \PqFlipAspTurbo\% of aspirated items.
The source token also shaped the free transcriptions of whisper-small on an English VOT continuum \citep{jang2026testing}; here the item intercepts absorb such constant effects of the source, and the slopes estimate the effects of the manipulated cues.
In large-v3 and large-v3-turbo, items with larger lexical preferences had smaller F0 slopes (Spearman $\rho$ \PqRhoFLarge{} and \PqRhoFTurbo, uncorrected $p$ \PqRhoFPLarge{} and \PqRhoFPTurbo; small: \PqRhoFSmall, $p$ \PqRhoFPSmall), so $w_{\mathrm{F0}}$ is a weight for real-word items with their lexical preferences.
A model with a VOT $\times$ F0 interaction gave a positive interaction in all three models; its main effects, the slopes at a VOT of 0~ms outside the stimulus range, gave F0 weights of \AmIxWSmall--\AmIxWTurbo, with an interval that included 0.5 for whisper-small, and its slopes at the mean stimulus, a post hoc variant, gave \PhIxMeanWLarge--\PhIxMeanWTurbo{} (\cref{app:cue}).
The stimuli kept the burst and aspiration energy, closure duration, and sentence context of the original onset; the item intercepts absorb their constant effect, and the slopes include their interaction with the manipulated cues.

\paragraph{Free transcription.}
To see what the models write on their own, we also transcribed the confirmation stimuli without forcing (secondary; its details were fixed after the forced-choice scoring, \cref{app:plans}).
The aspirated spelling appeared in \FreeAspSmall, \FreeAspLarge, and \FreeAspTurbo\% of the outputs.
Among outputs with a lenis or aspirated onset, the free choice agreed with the forced choice for \FreeAgreeSmall, \FreeAgreeLarge, and \FreeAgreeTurbo\% of stimuli, and a conditional logit over the \FreeItems{} items with both responses gave F0 weights of \WfZeroFreeSmall{} [\WfZeroFreeLoSmall, \WfZeroFreeHiSmall], \WfZeroFreeLarge{} [\WfZeroFreeLoLarge, \WfZeroFreeHiLarge], and \WfZeroFreeTurbo{} [\WfZeroFreeLoTurbo, \WfZeroFreeHiTurbo] (\cref{app:cue}).

%% file: tables_v2/t3_rq3.tex
\begin{table*}[t]
\centering\small
\begin{tabular}{lrrrr}
\toprule
Model & $\beta_{\mathrm{VOT}}$ & $\beta_{\mathrm{F0}}$ & $w_{\mathrm{F0}}$ & Holm $p$ \\
\midrule
small & \TabThreeVotSmall{} [\TabThreeVotLoSmall, \TabThreeVotHiSmall] & \TabThreeFzSmall{} [\TabThreeFzLoSmall, \TabThreeFzHiSmall] & \WfZeroSmall{} [\WfZeroLoSmall, \WfZeroHiSmall] & \WfZeroHolmSmall \\
large-v3 & \TabThreeVotLarge{} [\TabThreeVotLoLarge, \TabThreeVotHiLarge] & \TabThreeFzLarge{} [\TabThreeFzLoLarge, \TabThreeFzHiLarge] & \WfZeroLarge{} [\WfZeroLoLarge, \WfZeroHiLarge] & \WfZeroHolmLarge \\
large-v3-turbo & \TabThreeVotTurbo{} [\TabThreeVotLoTurbo, \TabThreeVotHiTurbo] & \TabThreeFzTurbo{} [\TabThreeFzLoTurbo, \TabThreeFzHiTurbo] & \WfZeroTurbo{} [\WfZeroLoTurbo, \WfZeroHiTurbo] & \WfZeroHolmTurbo \\
Ideal observer of productions & -- & -- & \WfZeroIdeal & -- \\
\bottomrule
\end{tabular}
\caption{Cue weights of pretrained Whisper models for the lenis--aspirated choice (\RqThreeItems{} source items, \RqThreeStimuli{} stimuli per model). Coefficients are in log-odds per natural standard deviation of each cue, from a linear mixed model with item intercepts fitted to the forced-choice log-odds of the aspirated over the lenis spelling; $w_{\mathrm{F0}} = |\beta_{\mathrm{F0}}| / (|\beta_{\mathrm{VOT}}| + |\beta_{\mathrm{F0}}|)$. Holm $p$: one-sided item-bootstrap $p$ for $w_{\mathrm{F0}} > 0.5$, computed as $(k+1)/(B+1)$ with $B = 2{,}000$ resamples of the source items and adjusted over the three models; all three values are the smallest attainable after adjustment. Brackets: 95\% item-bootstrap CIs. Status: confirmatory; the ideal-observer row is a descriptive baseline that was not tested.}
\label{tab:rq3}
\end{table*}

%% file: sec/07_rq4.tex
\section{RQ4: Does explicit knowledge help fine-tuning?}
\label{sec:rq4}

\subsection{Setup}
\label{sec:rq4-setup}

We fine-tuned whisper-small on nested subsets of the training pool with \RqFourTrainHOne{} and \RqFourTrainHTen{} hours of speech; the 10-hour size is confirmatory, because the pre-specified budget rule (72 hours of computation) excluded the full pool, projected at \PfFullH{} hours.
Four conditions were trained with three seeds each and the same data, steps, and backbone learning rate:
(i) standard fine-tuning;
(ii) an auxiliary head, a linear classifier on the encoder frames that predicts lenis, aspirated, fortis, or none from forced-alignment labels, added to the loss and removed at inference;
(iii) an F0 adapter, which adds two F0 features per frame to the encoder input through a zero-initialized linear layer; and
(iv) a shuffled-label head, trained on a fixed permutation of the head's labels, which separates the category information from the extra objective.
Training ran for \FtMaxSteps{} updates of \FtEffBatch{} utterances, and the checkpoint with the lowest development loss was used; in every run it was the checkpoint at step \FtSelStep, which had seen \FtSeenShare\% of the 10-hour subset.
The new modules had their own learning rate, chosen on development data before any test output was computed (\cref{app:finetune}).

The targeted metrics are the rates of series confusions and of coda substitutions per opportunity, pooled over clean and babble audio of the test set.
They were chosen after the test-set diagnosis of \cref{sec:rq1} (\cref{app:plans}); no test output of whisper-small or of a fine-tuned model was computed before the plan was committed.
Six one-sided hypotheses state that a condition lowers a targeted rate: the auxiliary head and the F0 adapter against standard fine-tuning, and the auxiliary head against the shuffled-label head, each for both metrics; the last two start with weight zero.
The test for each hypothesis is a sign-flip test over clusters, the ten Zeroth-Korean test speakers and the \FleursTestUtts{} FLEURS test utterances, which have no speaker labels.
The decision interval for the relative reduction is the wider of a cluster bootstrap and a grouped jackknife interval (95\%, not adjusted for multiplicity), and the smallest effect of interest is a 20\% relative reduction.
As fixed in the plan, error counts were averaged over seeds and the three runs per condition were treated as fixed, so the intervals exclude variation between training runs.
CER was compared outside this family with a non-inferiority margin of \RqFourMargin{} percentage points.

\begin{figure}[t]
\centering
\includegraphics[width=\columnwidth]{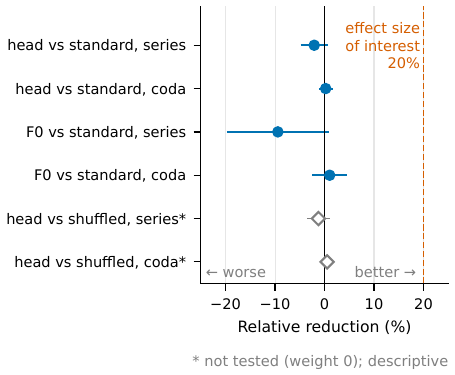}
\caption{Relative reduction of the targeted error rates at 10 hours (three seeds, test set) with decision intervals; positive values mean fewer errors with the knowledge condition. Dashed line: smallest effect of interest. Open grey markers: contrasts not tested. Status: confirmatory.}
\label{fig:rq4}
\end{figure}

\subsection{Results}
\label{sec:rq4-results}

None of the four tested hypotheses was rejected (\cref{fig:rq4}).
The upper decision bounds ranged from \RqFourKOneSHi\% to \RqFourKTwoCHi\%, so all four excluded the effect of interest.
For series confusions, the estimates went the other way: with the F0 adapter the rate was \RqFourFzRateSer\% against \RqFourStdRateSer\% for standard fine-tuning (relative reduction \RqFourKTwoSRel\%, interval \RqFourKTwoSLo{} to \RqFourKTwoSHi\%), higher in each seed, and with the auxiliary head the relative reduction was \RqFourKOneSRel\%; the one-sided tests do not assess this direction.
For coda substitutions, the seed-wise estimates changed sign across seeds for both knowledge conditions and for the shuffled-label contrast.
The shuffled-label contrasts, which were not tested, were \RqFourKThreeSRel\% (series) and \RqFourKThreeCRel\% (coda; seeds \PfSeedRateLoKThreeC\% to \PfSeedRateHiKThreeC\%).
The pre-specified sensitivity analyses and the last checkpoint gave estimates of similar size (\cref{tab:rq4sens}).
CER non-inferiority to standard fine-tuning was not shown: the differences were \RqFourKOneCerDiff{} percentage points for the auxiliary head and \RqFourKTwoCerDiff{} for the F0 adapter, with upper bounds of \RqFourKOneCerHi{} and \RqFourKTwoCerHi.

Standard fine-tuning lowered the CER of whisper-small from \FtZeroShotCer\% to \FtStdCer\% (seed mean), while no fine-tuned condition had a lower series-confusion rate than the zero-shot model (lowest \FtMinSerRate\% against \ZeroShotSerRate\%, without an interval; see Limitations).

The auxiliary head fitted its training labels: at the selected checkpoint, it predicted the stop categories of 64 training utterances with a cross-entropy of \RqFourMechCe{} nats against \RqFourMechPrior{} for the class prior, while the shuffled-label head stayed at its prior (\cref{fig:mechanism}).
In a post hoc comparison, both forms of knowledge changed the output less than the seed did: with the same seed, the auxiliary-head and standard runs produced different transcripts for \AFourAuxStd\% of test utterance-layers and the F0-adapter and standard runs for \AFourFzStd\%, while two seeds of standard fine-tuning differed for \AFourSeedStd\% (\cref{app:finetune}); the intervals above describe interventions of this strength.
On the \FtItems{} confirmation items scored for the fine-tuned models, the F0 adapter changed $w_{\mathrm{F0}}$ relative to standard fine-tuning by \FtWfDiff{} at 10 hours [\FtWfDiffLo, \FtWfDiffHi; items resampled, seeds not] and by \FtWfDiffOneH{} at 1 hour (secondary; \cref{fig:rq3-weights}b).

The knowledge conditions took about as long to train as standard fine-tuning (\cref{fig:costs}).
A standard run took \RqFourGpuHStd{} hours on the GPU of one Apple M3 Max laptop, with no cloud fees, and the auxiliary-head, F0-adapter, and shuffled-label runs took \RqFourGpuHAux, \RqFourGpuHFz, and \RqFourGpuHShuf{} hours; at \AHundredPrice{} USD per hour for one A100 GPU on Google Cloud, a standard run would cost at most \RqFourCloudStd{} USD.
The auxiliary head adds \RqFourParamsAux{} parameters during training and none at inference; the F0 adapter adds \RqFourParamsFz{} at both.
The main extra cost is preparation: forced alignment of the 10-hour subset took \RqFourPrepMfa{} CPU seconds and F0 extraction \RqFourPrepFz{} seconds.
The real-time factor at inference was \RqFourRtfStd{} for the standard model and \RqFourRtfFz{} for the F0-adapter model including F0 extraction.

%% file: sec/08_discussion.tex
\section{Discussion}
\label{sec:discussion}

Three results bear on the value of the knowledge.
The confusions it targets are rare (RQ1), the pretrained models already weight F0 above VOT (RQ3), and supplying the category or F0 during fine-tuning did not detectably lower the targeted error rates, with relative reductions above \RqFourKTwoCHi\% excluded for these runs (RQ4).
These results are consistent with one account: the models already weight the cue that the knowledge describes, so the knowledge had little left to add.
Text alone fixed about half of the confusions (RQ2); the knowledge would have to act on the rest.
Three alternatives also fit the fine-tuning comparison.
First, the training was short: the selected checkpoint had seen \FtSeenShare\% of the 10-hour subset.
Second, in point estimates, fine-tuning lowered CER but not the series-confusion rate (\cref{sec:rq4-results}), so the knowledge was added to a recipe that did not improve the targeted errors.
The training pool repeats its sentences (\PoolSents{} distinct sentences, \PoolReadings{} readings each on average), and fine-tuning may have fit the sentence text; training only the encoder, or on more varied text, would test this explanation.
Third, the remaining confusions may not depend on the cues: most of them wrote the most frequent category, lenis (post hoc; \cref{sec:rq1}), and the planned test of whether they fall on acoustically ambiguous tokens had too few error tokens to run.

The model weights were below the ideal-observer weight (\WfZeroSmall--\WfZeroTurbo{} against \WfZeroIdeal).
If this untested difference holds, the models gave VOT a larger share than the separability of the productions alone suggests, and three explanations are open.
First, for a model fitted to Whisper's training data, VOT stays informative: about two thirds of the original data are English, in which VOT separates the stop categories \citep{lisker1964cross}, and in Korean the shift from VOT to F0 is more advanced in younger speakers \citep{bang2018emergence,choi2020apparent} and differs across dialects \citep{lee2013speakers}.
Second, the two weights rest on different data: the ideal observer describes natural productions, in which VOT and F0 covary with each other and with burst and closure properties, while the stimuli vary VOT and F0 independently against the burst and closure of the original item.
Third, lexical preferences may flatten the F0 slopes more than the VOT slopes: in large-v3 and large-v3-turbo, items with larger preferences had smaller F0 slopes, and the VOT slopes showed no consistent relation (\cref{app:cue}).
Korean speech with speaker age and dialect labels would separate the Korean part of the first explanation from the other two.

Forced-choice scoring of resynthesized speech applies the design of phonetic perception experiments to a recognizer.
It requires no training and no listeners, and its cue weights agreed in direction with perception studies of Seoul listeners and, in point estimates, with the models' free transcriptions, whose intervals reached 0.5 for two models.
It measures the preference between two spellings, which includes the lexical preferences of the items.
It can compare cue use across models and training conditions without new recordings, and across speech varieties given recordings of each, such as Seoul and Kyungsang Korean.
Applied before fine-tuning, it measures how much weight a recognizer already gives the cue that the knowledge would supply.
Applied to band-limited stimuli, it would show whether the F0 weight survives when the fundamental is removed, which bears on the speech cost of attenuating low frequencies in frequency-selective hearing protectors \citep{hwang2026causal}.

The tested setting is whisper-small, up to 10 hours of fine-tuning, three runs per condition, and read speech.
Articulatory knowledge gave the largest gains when target data were scarce \citep{lee2023embedding,attia2025articulatory}; here the pretrained model had \WhisperKoHours{} hours of Korean data and already weighted the cue in the expected direction.

These results do not predict the value of the knowledge for conversational speech, where recognition has more room to improve: Whisper large-v2 had word error rates of 13.8--17.6\% on three English conversation test sets, against 2.7\% on read audiobooks \citep{radford2023robust}.
Three conditions behind the present results may change there.
Errors that phonetic knowledge targets may be more frequent: in spontaneous Korean speech, 23--41\% of Whisper's coda errors were phonologically motivated, and the errors differed by dialect \citep{yoon2026whisper}.
A text-only corrector may fix a smaller share of them, because transcripts of conversation contain fragments and self-repairs that give less sentence context than read sentences.
The cue weights may also differ: the cue that carries the lenis--aspirated contrast depends on prosodic position and on the speaker's age and dialect (\cref{sec:bg-phonetics}), and the weights measured here on resynthesized read sentences need not hold for the positions and speakers of conversation.
The confusion counts of \cref{sec:rq1}, the corrector of \cref{sec:rq2}, and the forced-choice scoring of \cref{sec:rq3} can test each condition on conversational recordings before knowledge is added.

\section*{Limitations}

\paragraph{Fine-tuning.}
The comparison covers one model size, one confirmatory size of 10 hours, a checkpoint at step \FtSelStep{} of \FtMaxSteps, one auxiliary-loss weight, and three seeds, which also differ by nondeterminism of the GPU backend.
The auxiliary-loss weight was chosen under an earlier shared learning rate, when the head hardly learned (in the weight search, auxiliary cross-entropy \AuxSharedCe{} nats against \AuxSharedPrior{} for the class prior), so another weight may have suited the final schedule; the separate learning rate of the new modules was the highest value of its grid, which may favour the null result.
The intervals treat the three runs per condition as fixed; a seed-level interval would rest on two degrees of freedom, so we report seed-wise values instead (\cref{app:finetune}).
The shuffled-label head took the auxiliary head's learning rate, which limits that comparison.
The babble noise was built from speakers who have other utterances in the fine-tuning pool; this affects both arms of comparisons between fine-tuned models, but only one arm of comparisons with the zero-shot model.
Most series-confusion events in the F0-adapter comparison came from the babble layer (\RqFourKTwoSNoisyShare\%); in clean audio alone the relative reduction was similar (\PfKTwoSClean\%; \cref{tab:rq4sens}).

\paragraph{Data and measurement.}
All speech is prompted reading; for Zeroth-Korean we infer this from its repeated prompt sentences.
The Zeroth-Korean test set has ten speakers, and FLEURS utterances have no speaker labels, which can make the intervals too narrow.
We do not know whether the pretrained models saw Zeroth-Korean or FLEURS audio in training; \PqItemsZT{} of the \RqThreeItems{} cue-weight items come from Zeroth-Korean training speakers, and memorized transcripts would enlarge the item intercepts and could flatten the cue slopes.
The items scored for the fine-tuned models come from utterances also used for checkpoint selection and, for the F0 adapter, for learning-rate selection.
The planned test of whether Whisper's confusions fall on acoustically ambiguous tokens had \AcuErrUsed{} error tokens, below its pre-specified minimum, and was not run.
The measurements were checked automatically, without human labels, and the 95\% limits of agreement spanned about three VOT standard deviations (\cref{sec:data-acoustic}).
Onset F0 covers a few glottal periods, and word-medial fortis onsets had a lower onset F0 than word-medial lenis onsets (\MedFortisFzZ{} against \MedLenisFzZ{} speaker-standardized units), which may reflect irregular voicing or tracking errors; we did not inspect pitch tracks.
The resynthesis shifted F0 over the whole vowel, which also changes the intonation of the syllable, and large pitch-synchronous shifts can distort the spectrum.
Spectral distance was measured only at the shortening seams, and as a covariate it left every F0-weight interval above 0.5 (\cref{tab:amend3}); at the shortest VOT step, where most of the aspiration had been cut out, \FreeOtherLoTwentyFive--\FreeOtherHiTwentyFive\% of free transcriptions per cell had neither a lenis nor an aspirated onset.

\paragraph{Correction experiment.}
The correctors and the judge are closed services whose version strings carry no release date; the calls were made on one day and cannot be repeated exactly.

\section*{Ethical considerations}

We used two public corpora released under CC BY 4.0 and made no recordings; no human participants were involved.
We do not reproduce corpus transcripts or references; the Korean examples are dictionary words.
The correction experiment sent corpus transcripts to commercial APIs, which the licences allow.

%% file: sec/A_appendix.tex
\appendix

\renewcommand{\dbltopfraction}{0.92}
\renewcommand{\textfraction}{0.05}
\section{Analysis plans, status of results, and deviations}
\label{app:plans}

These appendices give method details and the analyses and disclosures that the plans asked for; apart from the $p$ values of the four tested RQ4 contrasts in \cref{tab:rq4sens}, none enters a confirmatory decision.
The plans for the acoustic test analysis, RQ3, and RQ4 were committed together before the acoustic analysis touched the test set, before the RQ3 confirmation set was scored, and before any RQ4 test output was computed (commit \PlanCommit, \PlanDate).
Five amendments followed, each committed before the outputs it concerns were computed.
The post hoc analyses of the correction experiment and the additional checks below were defined in separate documents committed before they were computed (\cref{tab:plans}); committing a definition fixes it, and the results remain post hoc.
The direction count of \cref{sec:rq1} is the exception: it was computed during revision from stored outputs, without a committed definition.

\paragraph{Status.}
Confirmatory results come from tests planned before the test-set evaluation.
Secondary results were defined before the evaluation and are reported with CIs; where a plan asked for a $p$ value we give it without a decision.
Post hoc results were defined after the relevant outputs had been seen and are reported with point estimates and CIs.
Descriptive results summarize existing values.
\Cref{tab:status} lists the status of each result.

\paragraph{Test-set values seen before the plans.}
Before commit \PlanCommit, we had seen the text error counts of \cref{sec:rq1}, the CERs of the correction experiment, and the share of boundary tensification among surface fortis opportunities, which we saw on development and test data before choosing the spelling-based denominator (the development share alone leads to the same choice).
The decision rule of \cref{sec:rq1} was written after one development value had been seen, when the series confusions of the correction experiment had not been counted.
The targeted metrics of RQ4 were chosen after the zero-shot test error rates of large-v3 and large-v3-turbo had been seen.

\paragraph{Deviations.}
Free transcription (\cref{sec:rq3}) was defined as secondary before any confirmation scoring.
Its details were committed before it was run, but both took place after the forced-choice scoring.
For the shuffled-label contrasts of RQ4, which the plan gives weight zero and leaves untested, the analysis code reported a test status and the verdict sentence of another outcome; we follow the plan and report the values as descriptive, and the decisions are unchanged because a hypothesis with weight zero cannot be rejected.
The seed-wise directions of the RQ4 contrasts, which the plan asked for, were computed from stored rates after the main analysis.
A union of the error tokens of the two engines in the acoustic test analysis is reported only as a description (\cref{app:measurement}).

\paragraph{Additional post hoc checks.}
Four analyses were added after the main analyses were complete; their definitions were committed before computation (commit \ReviewPlanCommit, \ReviewPlanDate), they use stored outputs only, and they change no confirmatory decision.
They are two sets of cue-weight variants (extreme VOT steps dropped; other VOT scales; \cref{tab:posthoc}), the counts of confusions introduced by correction (\cref{sec:rq2}), and the output differences between fine-tuned runs (\cref{app:finetune}).

\paragraph{Not run.}
The plans also listed analyses that were not run or did not apply: large-v3-turbo fine-tuning with low-rank adapters (optional); counts of added and deleted codas; an F0-attribution check, which applied only if the F0-adapter contrast was rejected; the cross-entropy of the shuffled-label head against the true labels; and an F0 dependence of RQ3 in babble and a layer-wise probe of self-supervised models, which the RQ3 plan ruled out.

\begin{table}[h]
\centering\small
\begin{tabularx}{\columnwidth}{>{\raggedright\arraybackslash}X l l}
\toprule
Result & Section & Status \\
\midrule
Series confusions: shares, rates per opportunity & \ref{sec:rq1} & secondary \\
Series confusions by category and position & \ref{sec:rq1} & descriptive \\
Direction of series confusions & \ref{sec:rq1} & post hoc \\
Coda-substitution share & \ref{sec:rq1} & post hoc \\
Confusions fixed by full correction & \ref{sec:rq2} & secondary \\
Confusions introduced; fixed share by word class & \ref{sec:rq2} & post hoc \\
Cost-matched and log-prob comparisons & \ref{sec:rq2} & post hoc \\
Trailing hallucinations, guard, decoding & \ref{sec:rq2}, \ref{app:earlier} & post hoc \\
CER and cost of the correction conditions & \ref{sec:rq2}, \ref{app:earlier} & descriptive \\
Measurement agreement, literature patterns & \ref{sec:data-acoustic} & descriptive \\
Cue weights of the pretrained models & \ref{sec:rq3} & confirmatory \\
Cue-weight variants & \ref{sec:rq3}, \ref{app:cue} & post hoc \\
Amendment checks; lexical preferences & \ref{sec:rq3}, \ref{app:cue} & descriptive \\
Interaction slopes at the mean stimulus & \ref{sec:rq3}, \ref{app:cue} & post hoc \\
Free transcription; model differences & \ref{sec:rq3}, \ref{app:cue} & secondary \\
Four tested RQ4 contrasts & \ref{sec:rq4} & confirmatory \\
RQ4 sensitivity, last checkpoint, CER non-inferiority, $w_{\mathrm{F0}}$ after fine-tuning & \ref{sec:rq4}, \ref{app:finetune} & secondary \\
Shuffled-label contrasts; seed-wise values & \ref{sec:rq4}, \ref{app:finetune} & descriptive \\
Output differences between runs & \ref{sec:rq4}, \ref{app:finetune} & post hoc \\
CER after fine-tuning; costs & \ref{sec:rq4} & descriptive \\
Acoustic test analysis (not run) & \ref{app:measurement} & descriptive \\
\bottomrule
\end{tabularx}
\caption{Status of the reported results.}
\label{tab:status}
\end{table}

\begin{table}[h]
\centering\small
\begin{tabularx}{\columnwidth}{>{\raggedright\arraybackslash}X l l}
\toprule
Document & Commit & Date \\
\midrule
Plans: acoustic test analysis, RQ3, RQ4 & \PlanAcousticCommit & \PlanAcousticDate \\
RQ3 scoring: which tokens are summed; computation backend & \AmendOneCommit & \AmendOneDate \\
RQ3 stimuli: measurement range of the manipulation check & \AmendTwoCommit & \AmendTwoDate \\
RQ3: added descriptive analyses (confirmatory test unchanged) & \AmendThreeCommit & \AmendThreeDate \\
RQ4: mechanism check and last-checkpoint description added & \AmendFourCommit & \AmendFourDate \\
RQ4: separate learning rate for the new modules & \AmendFiveCommit & \AmendFiveDate \\
Post hoc analyses of the correction experiment & \PostHocPlanCommit & \PostHocPlanDate \\
Additional post hoc checks & \ReviewPlanCommit & \ReviewPlanDate \\
\bottomrule
\end{tabularx}
\caption{Analysis plans and amendments, with the first commit of each document. The repository holds each document as of these commits; the full commit history is available on request.}
\label{tab:plans}
\end{table}

\section{Acoustic measurement}
\label{app:measurement}

Our main measurer detects the release as the largest 3-ms rise of energy above 2~kHz and the onset of voicing as the start of 20~ms of continuous autocorrelation voicing with low-frequency energy within 15~dB of its maximum.
Tokens were excluded by rules fixed before measurement: failed alignment or word mapping, no detectable release or onset of voicing, a measurement that moves by more than 5~ms when the analysis window is shifted by 20~ms, a release at the window edge, and aligned stop segments shorter than 20~ms.

\begin{figure*}[t]
\centering
\includegraphics[width=\textwidth]{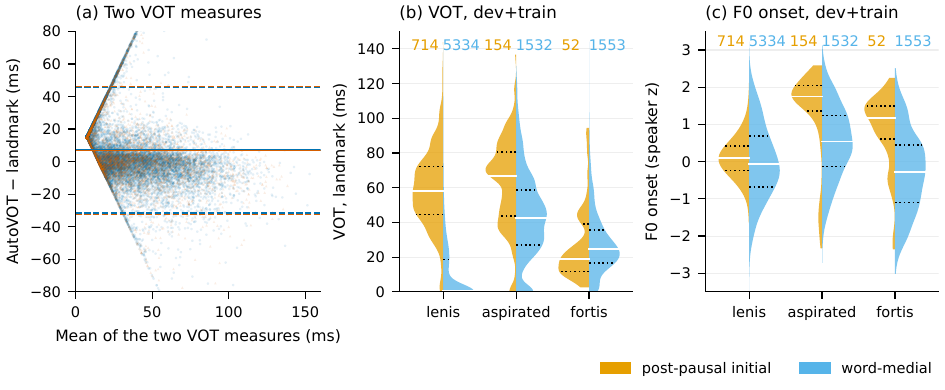}
\caption{(a) Difference between the two VOT measurers against their mean for development and training tokens; the solid line is the mean difference and the dashed lines are the 95\% limits of agreement. (b) VOT and (c) onset F0 of lenis, aspirated, and fortis stops and affricates in two of the three position classes, word-initial after a pause and word-medial, with token counts; word-initial tokens without a preceding pause are not shown. Status: descriptive.}
\label{fig:validity}
\end{figure*}

\begin{figure*}[t]
\centering
\includegraphics[width=\textwidth]{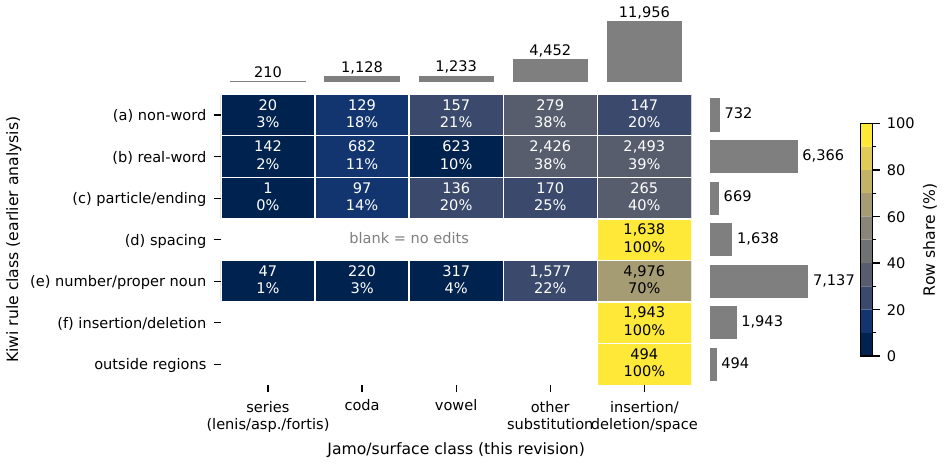}
\caption{Character errors on the test set cross-classified by the rule classes of the correction experiment (rows) and the onset, coda, and vowel classes of \cref{sec:rq1} (columns). Status: post hoc.}
\label{fig:errtype}
\end{figure*}

In \cref{fig:validity}a, AutoVOT was \AgreeBias~ms longer on average.
The lower edge of the plot comes from AutoVOT's minimum VOT of 15~ms; the upper edge comes from tokens, mostly word-medial lenis stops voiced during closure, for which the main measurer found voicing at the release while AutoVOT, which assumes a voiceless stop, returned a positive value.
We kept the main measurer as primary because it was fixed before measurement, measures voiced as well as voiceless onsets, and reproduced all four literature patterns on the development and training set; \cref{tab:posthoc} gives the cue weights with an AutoVOT-based scale.
\Cref{fig:errtype} compares the error classes of the correction experiment, assigned by a rule classifier built on the Kiwi analyzer, with the classes of \cref{sec:rq1}.

\paragraph{Acoustic test analysis.}
The planned confirmatory test asked whether the series confusions of large-v3 fall on tokens that a frozen two-cue linear classifier (VOT and F0, fixed on development and training tokens) finds ambiguous, using the AUC of the classifier's confidence for error against correct tokens, stratified by category and position, with a one-sided within-stratum permutation test at level 0.05 and a minimum of 8 error tokens; the plan called it a low-powered test (power \PtPower{} at 8 tokens and a true AUC of 0.595).
Only \AcuErrUsed{} error tokens were usable (\PtSpkErr{} from one speaker), so the test was not run.
Descriptively, the stratified AUC was \PtAuc{} (unstratified \PtAucUnstrat), \PtAucNoSpk{} without that speaker (\PtErrNoSpk{} tokens), and \PtLosoLo--\PtLosoHi{} with one of the three speakers with errors left out; for large-v3-turbo it was \PtWltAuc{} (\PtWltErr{} tokens), and for the union of the two engines \PtUnionAuc{} (\PtUnionErr{} tokens, permutation $p$ \PtUnionP).
The classifier recovered the surface category of the test tokens with an accuracy of \PtQfAcc{} (balanced \PtQfBal; recall \PtQfRecLen{} lenis, \PtQfRecAsp{} aspirated, \PtQfRecFor{} fortis), so the two cues did not separate fortis tokens; for the intended category of error tokens it scored \PtRecWl{} and \PtRecWlt{} against majority baselines of \PtRecMajWl{} and \PtRecMajWlt.
The median percentile of the \PtQsN{} error tokens classed as acoustic substitutions within their category's distribution was \PtQsMed, so the pre-specified check of a median at or below 0.25 was not met.

\section{Text-only correction experiment}
\label{app:earlier}

\Cref{tab:names} maps the names in this paper to the labels in the analysis plans and records.

\begin{table}[h]
\centering\small
\begin{tabularx}{\columnwidth}{>{\raggedright\arraybackslash}X l}
\toprule
Name in this paper & Label in the records \\
\midrule
no correction & C0 \\
rule edits only & C1 \\
full correction & C2 \\
random routing (expected value) & C3 \\
log-prob routing & C4 \\
judge routing & C5 \\
rule-plus-judge routing & C6 \\
error-count oracle & C7 \\
stronger corrector (\texttt{\ModelStrong}) & g38f \\
cheaper corrector (\texttt{\ModelCheap}) & g35fl \\
large-v3 / large-v3-turbo engine & wl3 / wl3t \\
\bottomrule
\end{tabularx}
\caption{Condition names.}
\label{tab:names}
\end{table}

\input{tables_v2/t2_rq2}

\paragraph{Design.}
The plan of the experiment tested rule-plus-judge routing against random routing at the same call rate, against no correction, and for non-inferiority to full correction.
The rule flag was selected on development data from a set of Korean text rules: a rule was kept if its mean single-rule area under the ROC curve over the four layers was at least 0.55, or if it raised weighted precision by at least 0.10 over the base rate with at least 20 flagged utterance-layers, and in either case if it flagged fewer than 10\% of normalized development references.
Only the numeral-and-unit rule passed.
A guard, chosen on development data, kept the original transcript whenever the corrector changed more than 30\% of its characters.

\paragraph{Non-inferiority.}
The plan interpreted the non-inferiority test only if full correction lowered CER with a lower confidence limit above \CondGThresh{} percentage points.
With the stronger corrector the gain was \CondGDeltaStrong{} percentage points (lower limit \CondGLoStrong), so the test was interpretable; with the cheaper corrector it was \CondGDeltaCheap{} (lower limit \CondGLoCheap), so it was not.

\paragraph{Whitespace.}
With the stronger corrector, the CER difference between rule-plus-judge routing and full correction was \WsMain{} percentage points under the normalization of \cref{sec:data-scoring}, \WsNfcStrip{} under Unicode NFC with leading and trailing spaces removed, and \WsNfcOnly{} under NFC alone, against a non-inferiority margin of \WsMargin.
The last value differs because Whisper writes a leading space before almost every transcript, which counts as an insertion only in uncorrected outputs.

\begin{figure*}[t]
\centering
\includegraphics[width=\textwidth]{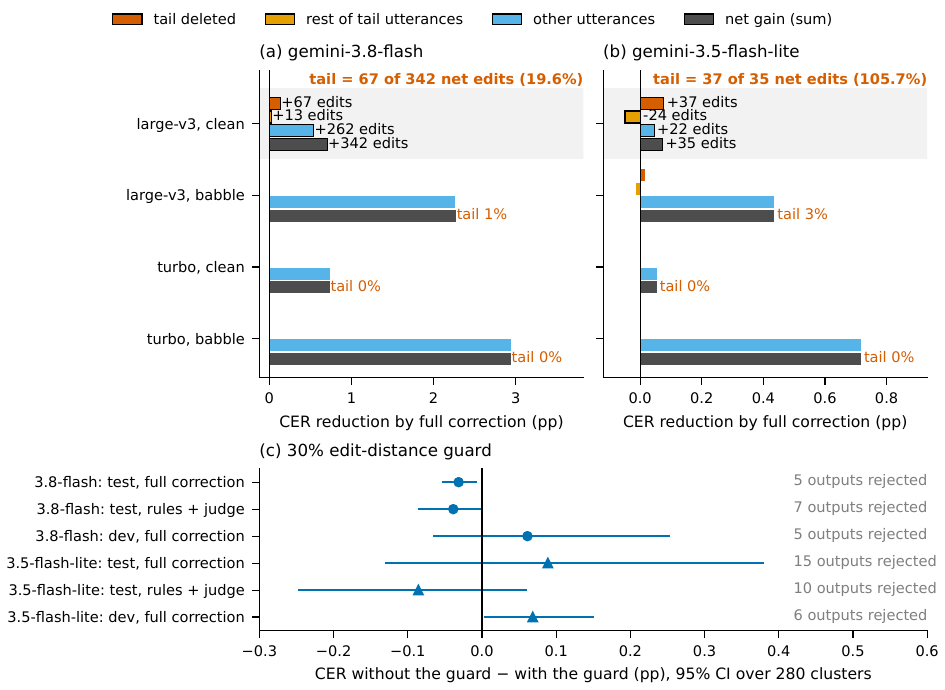}
\caption{(a, b) Gain of full correction in each layer, split into deleted trailing hallucination, the rest of the utterances that had such a tail, and all other utterances. In (b), the tail share in the large-v3 clean layer exceeds 100\% because the rest of the tail utterances had a negative net gain. (c) CER without minus with the length guard, with 95\% CIs over \ClusterN{} clusters. Status: post hoc.}
\label{fig:tail}
\end{figure*}

\paragraph{Trailing hallucinations and the guard.}
In the large-v3 clean layer the cheaper corrector made a net gain of \GainEditsCheapClean{} characters: \TailEditsCheapClean{} from deleted trailing hallucinations, \TailRestCheapClean{} in the rest of those transcripts, and \TailOutsideCheapClean{} in all other utterances (\cref{fig:tail}).
The guard blocked a tail deletion in \GuardBlockedCheap{} utterances with the cheaper corrector and \GuardBlockedStrong{} with the stronger one.

\begin{figure*}[t]
\centering
\includegraphics[width=\textwidth]{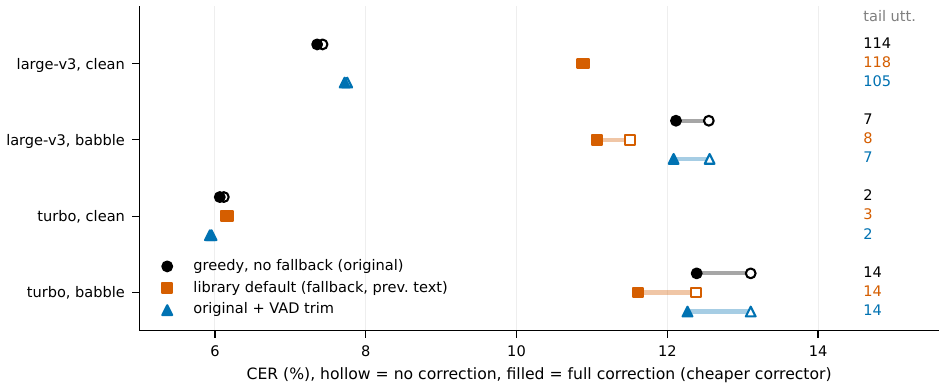}
\caption{Test CER without correction (open markers) and with full correction by the cheaper corrector (filled markers) under three decoding settings; numbers on the right count utterances with a trailing hallucination. Status: post hoc.}
\label{fig:decoding}
\end{figure*}

\paragraph{Decoding settings.}
The library's default settings, which add temperature fallback and conditioning on previous text, raised the uncorrected CER on large-v3 clean audio by \DecOneNoCorrLargeClean{} percentage points [\DecOneNoCorrLargeCleanLo, \DecOneNoCorrLargeCleanHi]; in the outputs, trailing hallucinations became repeated sentences, which the corrector did not remove (\cref{tab:decoding,fig:decoding}).

\input{tables_v2/t4_decoding}

\section{Cue-weight analysis}
\label{app:cue}

\paragraph{RQ3 stimuli.}
VOT was shortened by cutting out the middle of the aspiration and lengthened by inserting, in temporal order, 20-ms stretches from different positions within it, with cuts at zero crossings and 2-ms linear cross-fades; in \PqOverlap{} of the \PqStimAll{} stimuli the inserted stretches overlapped in the source.
F0 was shifted with Praat; the range was set from the productions, in which lenis and aspirated onsets differed in F0 level over the vowel and by \FzContourDiff{} semitones in onset-minus-midpoint F0.
Items that failed the resynthesis check were removed whole: \PqItemFailZD{} of \PqItemNZD{} Zeroth-Korean development, \PqItemFailZT{} of \PqItemNZT{} training, and \PqItemFailFD{} of \PqItemNFD{} FLEURS items (\cref{tab:stimex}).
Exclusions for VOT error concentrated at the lowest F0 step, leaving \PqKeptFzM{} stimuli at $-6.5$ semitones against \PqKeptFzZ{} at 0.
Re-measuring the \PqRemN{} original tokens with a widened pitch range changed VOT by more than 5~ms for \PqRemVot{} and F0 by more than one semitone for \PqRemFz.
Development stimuli scored on CPU and on the Apple GPU backend differed in $L$ by at most \PqDlSmall, \PqDlLarge, and \PqDlTurbo{} $\times 10^{-3}$ nats; the confirmation set was scored on CPU.

\begin{table}[h]
\centering\small\setlength{\tabcolsep}{4pt}
\begin{tabularx}{\columnwidth}{>{\raggedright\arraybackslash}X r r r}
\toprule
Stimuli & Zeroth dev & Zeroth train & FLEURS dev \\
\midrule
Resynthesis check failed & \PqExRsZD & \PqExRsZT & \PqExRsFD \\
VOT off target & \PqExVotZD & \PqExVotZT & \PqExVotFD \\
F0 off target & \PqExFzZD & \PqExFzZT & \PqExFzFD \\
Vowel lost voiced frames & \PqExVdZD & \PqExVdZT & \PqExVdFD \\
Item with fewer than 20 left & \PqExLtZD & \PqExLtZT & \PqExLtFD \\
Kept & \PqExKeptZD & \PqExKeptZT & \PqExKeptFD \\
\bottomrule
\end{tabularx}
\caption{RQ3 stimuli excluded by the pre-specified checks, by source stratum (development and confirmation items together). Status: descriptive.}
\label{tab:stimex}
\end{table}

\begin{table*}[t]
\centering\small
\begin{tabular}{l c c c}
\toprule
Check & small & large-v3 & large-v3-turbo \\
\midrule
Main effects with a VOT $\times$ F0 interaction & \AmIxWSmall{} [\AmIxLoSmall, \AmIxHiSmall] & \AmIxWLarge{} [\AmIxLoLarge, \AmIxHiLarge] & \AmIxWTurbo{} [\AmIxLoTurbo, \AmIxHiTurbo] \\
Shortening-seam spectral distance as covariate & \AmSeamWSmall{} [\AmSeamLoSmall, \AmSeamHiSmall] & \AmSeamWLarge{} [\AmSeamLoLarge, \AmSeamHiLarge] & \AmSeamWTurbo{} [\AmSeamLoTurbo, \AmSeamHiTurbo] \\
Zeroth-Korean items only, speaker clusters & \AmZoWSmall{} [\AmZoLoSmall, \AmZoHiSmall] & \AmZoWLarge{} [\AmZoLoLarge, \AmZoHiLarge] & \AmZoWTurbo{} [\AmZoLoTurbo, \AmZoHiTurbo] \\
Items with a lenis original only & \AmLenOnlyWSmall{} [\AmLenOnlyLoSmall, \AmLenOnlyHiSmall] & \AmLenOnlyWLarge{} [\AmLenOnlyLoLarge, \AmLenOnlyHiLarge] & \AmLenOnlyWTurbo{} [\AmLenOnlyLoTurbo, \AmLenOnlyHiTurbo] \\
Items with an aspirated original only & \AmAspOnlyWSmall{} [\AmAspOnlyLoSmall, \AmAspOnlyHiSmall] & \AmAspOnlyWLarge{} [\AmAspOnlyLoLarge, \AmAspOnlyHiLarge] & \AmAspOnlyWTurbo{} [\AmAspOnlyLoTurbo, \AmAspOnlyHiTurbo] \\
\bottomrule
\end{tabular}
\caption{F0 weights $w_{\mathrm{F0}}$ in the checks of the third plan amendment, with 95\% bootstrap CIs over items (over Zeroth-Korean speakers in the Zeroth-only row). Status: descriptive.}
\label{tab:amend3}
\end{table*}

\paragraph{RQ3 model checks.}
The third amendment fixed five descriptive checks after the development items had been scored and before the confirmation set was scored (\cref{tab:amend3}).
The VOT $\times$ F0 interaction coefficient was \AmIxBSmall{} [\AmIxBLoSmall, \AmIxBHiSmall], \AmIxBLarge{} [\AmIxBLoLarge, \AmIxBHiLarge], and \AmIxBTurbo{} [\AmIxBLoTurbo, \AmIxBHiTurbo] log-odds per squared standard deviation for small, large-v3, and large-v3-turbo.
In that model VOT was scaled but not centred; the weights from its slopes at the mean confirmation stimulus (VOT \PqMeanVot~ms; \PhIxMeanWSmall, \PhIxMeanWLarge, \PhIxMeanWTurbo) were computed after the confirmation results were known.
In the two pre-specified saturation checks (secondary), the F0 weight on the central part of the grid was \PqSatCenSmall, \PqSatCenLarge, and \PqSatCenTurbo, less than 0.1 above the main values, and a binomial model of $\sigma(L)$ gave \PqSatGlmSmall, \PqSatGlmLarge, and \PqSatGlmTurbo, but \PqSatShareSmall--\PqSatShareLarge\% of stimuli had $\sigma(L)$ below 0.01 or above 0.99, where that model has little information.
The differences in $w_{\mathrm{F0}}$ were \PqDiffLS{} [\PqDiffLSLo, \PqDiffLSHi] for large-v3 minus small and \PqDiffTL{} [\PqDiffTLLo, \PqDiffTLHi] for large-v3-turbo minus large-v3.
The 50\% crossing of the per-item boundary was undefined for \PqBndUndefSmall, \PqBndUndefLarge, and \PqBndUndefTurbo{} of \PqBndTotSmall{} (item, F0 step) curves, so we report no boundaries.
The median item intercept was \PqIcLenSmall, \PqIcLenLarge, and \PqIcLenTurbo{} log-odds for lenis items and \PqIcAspSmall, \PqIcAspLarge, and \PqIcAspTurbo{} for aspirated items.
The Spearman correlation of item VOT slopes with absolute item intercepts was \PqRhoVSmall, \PqRhoVLarge, and \PqRhoVTurbo; the amendment fixed that a negative correlation of the F0 slopes qualifies the interpretation of $w_{\mathrm{F0}}$, as \cref{sec:rq3-results} does.

\paragraph{Cue-weight variants.}
\Cref{tab:posthoc} refits the model of \cref{sec:rq3} without the extreme VOT steps and re-expresses the estimates with other VOT scales: AutoVOT on the same tokens, and either measurer on stops only (\PhStopsLenisN{} lenis and \PhStopsAspN{} aspirated), since affricates are \PqAffItems{} of the \RqThreeItems{} items.
Dropping both extreme steps lowered the estimates by a few hundredths; every alternative scale was smaller than the main one and raised $w_{\mathrm{F0}}$, with ideal-observer weights of \PhScaleAutoIdeal, \PhScaleStopsIdeal, and \PhScaleAutoStopsIdeal.

\begin{table*}[t]
\centering\small
\begin{tabular}{l c c c}
\toprule
Variant & small & large-v3 & large-v3-turbo \\
\midrule
Main analysis (\cref{tab:rq3}) & \WfZeroSmall{} [\WfZeroLoSmall, \WfZeroHiSmall] & \WfZeroLarge{} [\WfZeroLoLarge, \WfZeroHiLarge] & \WfZeroTurbo{} [\WfZeroLoTurbo, \WfZeroHiTurbo] \\
25~ms step dropped (\PhDropOneN{} stimuli) & \PhDropOneWSmall{} [\PhDropOneLoSmall, \PhDropOneHiSmall] & \PhDropOneWLarge{} [\PhDropOneLoLarge, \PhDropOneHiLarge] & \PhDropOneWTurbo{} [\PhDropOneLoTurbo, \PhDropOneHiTurbo] \\
25 and 100~ms steps dropped (\PhDropTwoN{} stimuli) & \PhDropTwoWSmall{} [\PhDropTwoLoSmall, \PhDropTwoHiSmall] & \PhDropTwoWLarge{} [\PhDropTwoLoLarge, \PhDropTwoHiLarge] & \PhDropTwoWTurbo{} [\PhDropTwoLoTurbo, \PhDropTwoHiTurbo] \\
VOT scale from AutoVOT (SD \PhScaleAutoSD~ms) & \PhScaleAutoWSmall{} [\PhScaleAutoLoSmall, \PhScaleAutoHiSmall] & \PhScaleAutoWLarge{} [\PhScaleAutoLoLarge, \PhScaleAutoHiLarge] & \PhScaleAutoWTurbo{} [\PhScaleAutoLoTurbo, \PhScaleAutoHiTurbo] \\
Main measurer, stops only (SD \PhScaleStopsSD~ms) & \PhScaleStopsWSmall{} [\PhScaleStopsLoSmall, \PhScaleStopsHiSmall] & \PhScaleStopsWLarge{} [\PhScaleStopsLoLarge, \PhScaleStopsHiLarge] & \PhScaleStopsWTurbo{} [\PhScaleStopsLoTurbo, \PhScaleStopsHiTurbo] \\
AutoVOT, stops only (SD \PhScaleAutoStopsSD~ms) & \PhScaleAutoStopsWSmall{} [\PhScaleAutoStopsLoSmall, \PhScaleAutoStopsHiSmall] & \PhScaleAutoStopsWLarge{} [\PhScaleAutoStopsLoLarge, \PhScaleAutoStopsHiLarge] & \PhScaleAutoStopsWTurbo{} [\PhScaleAutoStopsLoTurbo, \PhScaleAutoStopsHiTurbo] \\
\bottomrule
\end{tabular}
\caption{Variants of the F0 weight $w_{\mathrm{F0}}$ with 95\% item-bootstrap CIs (2,000 resamples). Status: post hoc, except the first row (confirmatory).}
\label{tab:posthoc}
\end{table*}

\begin{figure*}[t]
\centering
\includegraphics[width=\textwidth]{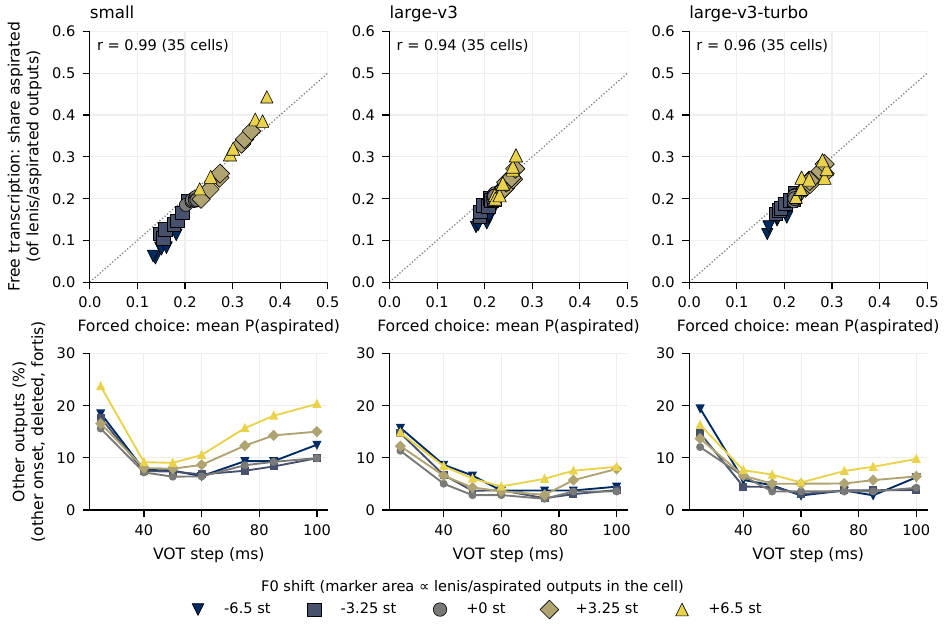}
\caption{Free transcription of the confirmation stimuli. Top: share of aspirated spellings among lenis or aspirated outputs in each cell of the manipulation grid against the mean forced-choice probability of the aspirated spelling. Bottom: share of other outputs per cell. Status: secondary.}
\label{fig:free}
\end{figure*}

\paragraph{Free transcription.}
\Cref{fig:free} compares the free and forced choices cell by cell.
Outputs other than a lenis or aspirated onset were most frequent at the shortest VOT step, where most of the aspiration had been cut out, which suggests an artefact of the resynthesis.
The free-transcription weights come from a conditional logit, a different model from the forced-choice weights, and we did not test the difference.

\section{Fine-tuning}
\label{app:finetune}

\paragraph{Training details.}
The backbone learning rate was 3e-6 with a warm-up of 50 updates and a constant rate after it; each update used \FtEffBatch{} utterances in single precision.
Development loss was evaluated every 50 steps, and the checkpoint with the lowest loss was used; it had seen \FtSeenUtts{} of the \FtTrainUtts{} utterances of the 10-hour subset.
The auxiliary-loss weight was 0.1, chosen from 0.1, 0.3, and 1.0.

Development diagnostics before any test output showed that the new modules hardly changed at the shared learning rate, so the fifth amendment gave them a separate learning rate, chosen from 3e-5, 3e-4, and 3e-3 (10, 100, and 1,000 times the backbone rate) with one seed at 1 hour.
Among values whose checkpoint met a pre-specified mechanism criterion (auxiliary cross-entropy below the class-prior baseline; shuffling F0 changing the greedy output of at least four of 64 development utterances), the value with the lowest development CER was taken.
Only the highest value met the criterion for either module; with it, shuffling F0 changed the output of \PfFzChanged{} of 64 development utterances.
The shuffled-label head used the auxiliary head's value.
Gradient norms were clipped separately for the backbone and the new modules, so the backbone update was the same as in standard fine-tuning.

The cloud price (checked on 2026-11-27) comes from a price table without a region label, although the plan named the us-central1 region; the A100 is faster than the laptop GPU, so the cloud cost is an upper bound.
The real-time factor was measured once on development data.

\begin{figure*}[t]
\centering
\includegraphics[width=\textwidth]{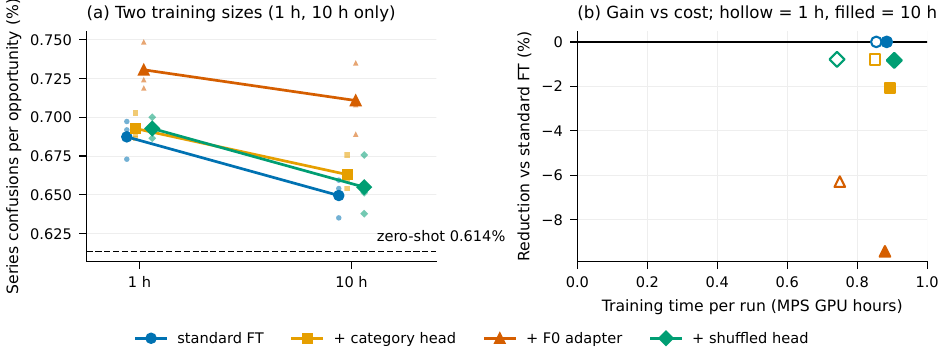}
\caption{(a) Series confusions per opportunity for each condition after training on 1 and 10 hours (seed means; small markers are single seeds; only two training sizes). (b) Relative reduction against standard fine-tuning versus training time per run. Status: descriptive summary of the confirmatory data.}
\label{fig:costs}
\end{figure*}

\begin{figure*}[t]
\centering
\includegraphics[width=\textwidth]{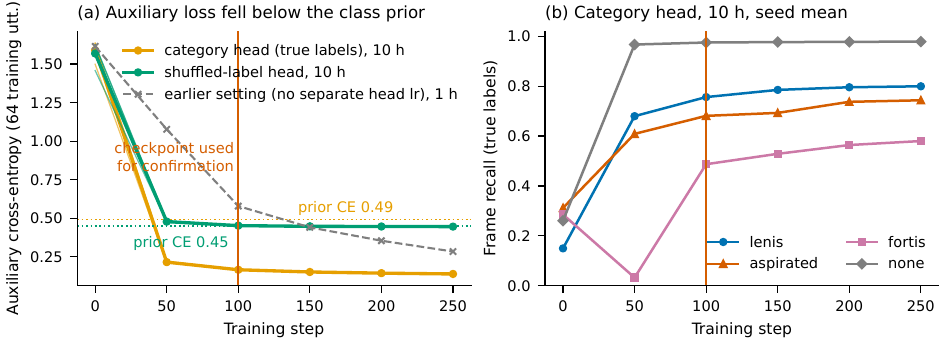}
\caption{(a) Cross-entropy of the auxiliary head on 64 fixed training utterances during training, with the class prior as reference; the dashed curve is a run with the earlier setting (no separate learning rate for the head), which was replaced before the confirmatory runs and is shown for reference only. (b) Frame recall of each category for the auxiliary head at 10 hours. The vertical line marks the checkpoint used for the confirmatory comparison. Status: secondary.}
\label{fig:mechanism}
\end{figure*}

\begin{table*}[t]
\centering\small\setlength{\tabcolsep}{4pt}
\begin{tabular}{l r r r r r r}
\toprule
 & \multicolumn{2}{c}{Auxiliary head vs.\ standard} & \multicolumn{2}{c}{F0 adapter vs.\ standard} & \multicolumn{2}{c}{Auxiliary vs.\ shuffled-label head} \\
\cmidrule(lr){2-3}\cmidrule(lr){4-5}\cmidrule(lr){6-7}
 & series & coda & series & coda & series & coda \\
\midrule
Cluster sign-flip $p$ (one-sided) & \PfKOneSP & \PfKOneCP & \PfKTwoSP & \PfKTwoCP & \PfKThreeSP & \PfKThreeCP \\
Clean audio only & \PfKOneSClean & \PfKOneCClean & \PfKTwoSClean & \PfKTwoCClean & \PfKThreeSClean & \PfKThreeCClean \\
Zeroth-Korean only & \PfKOneSZo & \PfKOneCZo & \PfKTwoSZo & \PfKTwoCZo & \PfKThreeSZo & \PfKThreeCZo \\
FLEURS only & \PfKOneSFl & \PfKOneCFl & \PfKTwoSFl & \PfKTwoCFl & \PfKThreeSFl & \PfKThreeCFl \\
FLEURS sentence-group clusters & \PfKOneSSent & \PfKOneCSent & \PfKTwoSSent & \PfKTwoCSent & \PfKThreeSSent & \PfKThreeCSent \\
\quad its $p$ & \PfKOneSSentP & \PfKOneCSentP & \PfKTwoSSentP & \PfKTwoCSentP & \PfKThreeSSentP & \PfKThreeCSentP \\
One test speaker left out, lowest & \PfKOneSLosoLo & \PfKOneCLosoLo & \PfKTwoSLosoLo & \PfKTwoCLosoLo & \PfKThreeSLosoLo & \PfKThreeCLosoLo \\
One test speaker left out, highest & \PfKOneSLosoHi & \PfKOneCLosoHi & \PfKTwoSLosoHi & \PfKTwoCLosoHi & \PfKThreeSLosoHi & \PfKThreeCLosoHi \\
Last checkpoint & \PlKOneS & \PlKOneC & \PlKTwoS & \PlKTwoC & \PlKThreeS & \PlKThreeC \\
\quad interval, lower & \PlKOneSLo & \PlKOneCLo & \PlKTwoSLo & \PlKTwoCLo & \PlKThreeSLo & \PlKThreeCLo \\
\quad interval, upper & \PlKOneSHi & \PlKOneCHi & \PlKTwoSHi & \PlKTwoCHi & \PlKThreeSHi & \PlKThreeCHi \\
\bottomrule
\end{tabular}
\caption{RQ4 at 10 hours: one-sided $p$ of the main analysis, pre-specified variants as relative reductions in \% (positive = fewer errors with the first-named condition), and the description at the last checkpoint. The shuffled-label contrasts were not tested (weight zero), so their $p$ is descriptive, and their last-checkpoint values were computed regardless of the auxiliary-head result. The last-checkpoint interval is the wider of a cluster bootstrap and a grouped jackknife. Status: $p$ of the four tested contrasts confirmatory, the rest secondary.}
\label{tab:rq4sens}
\end{table*}

\paragraph{RQ4 seed-wise values and sensitivity.}
For series confusions, the seed-wise relative reductions were \SeedKTwoSOne, \SeedKTwoSTwo, and \SeedKTwoSThree\% for the F0 adapter and \SeedKOneSOne, \SeedKOneSTwo, and \SeedKOneSThree\% for the auxiliary head; for coda substitutions, \SeedKTwoCOne, \SeedKTwoCTwo, and \SeedKTwoCThree\% and \SeedKOneCOne, \SeedKOneCTwo, and \SeedKOneCThree\%.
In \cref{tab:rq4sens}, the series-confusion estimates of the tested contrasts kept their sign in every variant, and the coda estimates, all close to zero, changed sign in some; in clean audio alone the coda contrast of the F0 adapter was \RqFourKTwoCCleanRel\%.
About \PfKOneSNoisy\% of events came from the babble layer, and Zeroth-Korean supplied \PfOppZeroth\% of the series opportunities.
The planned power calculation at the development base rate of large-v3 on clean audio (\PfMdeBaseLow\%) gave a smallest detectable relative reduction (power 0.8) of \PfMdeSerLow\% for series confusions, and \PfMdeSerMid\% at a base rate of 0.5\%, near the rates of the fine-tuned models.
No run met the pre-specified exclusion rule.
With the secondary, surface-based denominator, series confusions per opportunity were \PfSurfZs\% for zero-shot whisper-small and \PfSurfStd, \PfSurfAux, \PfSurfFz, and \PfSurfShuf\% for the four conditions at 10 hours.
CER non-inferiority was not shown at the descriptive margin of 0.10 percentage points either.
The one-sided bootstrap $p$ of the 10-hour difference in $w_{\mathrm{F0}}$ after fine-tuning was \PqFtLinkP, the smallest possible with \PqFtB{} replicates, outside the Holm family and without a decision threshold.

\paragraph{RQ4 mechanism and tuning.}
At 1 hour the auxiliary head reached a cross-entropy of \PmAuxOneCe{} nats against a class prior of \PmAuxOnePrior{} and a frame accuracy of \PmAuxOneAcc{} against \PmAuxOneMaj{} for the majority class (10 hours: \PmAuxTenCe, \PmAuxTenPrior, \PmAuxTenAcc, \PmAuxTenMaj).
The shuffled-label head stayed at \PmShufOneCe{} against \PmShufOnePrior{} (accuracy \PmShufOneAcc{} against \PmShufOneMaj) at 1 hour and \PmShufTenCe{} against \PmShufTenPrior{} at 10 hours, on its shuffled labels.
The selected F0-adapter value contributed \PfFzRatio\% of the layer-0 hidden state and was taken although its development CER (\PfFzCerSel\%) was higher than that of a value that failed the mechanism criterion (\PfFzCerLow\%), as the selection rule specifies.
\Cref{tab:tuning} lists the development tuning runs; the development values of the knowledge conditions are optimistic because they were selected on the same data, and the test comparisons do not use them.

\begin{table}[h]
\centering\small
\begin{tabularx}{\columnwidth}{l r >{\raggedright\arraybackslash}X}
\toprule
Condition & Runs & What was tuned \\
\midrule
Standard & \PfTuneStd & backbone learning rate \\
Auxiliary head & \PfTuneAux & loss weight; new-module learning rate \\
F0 adapter & \PfTuneFz & new-module learning rate \\
Shuffled-label head & 0 & takes the auxiliary head's values \\
\bottomrule
\end{tabularx}
\caption{Development tuning runs per RQ4 condition (1 hour, seed 0); the other conditions inherit the backbone settings from the standard runs. Status: descriptive.}
\label{tab:tuning}
\end{table}

\paragraph{Output differences between fine-tuned runs.}
Over the test utterances in both layers, the transcripts of same-seed auxiliary-head and standard runs differed for \AFourAuxStd\% of utterance-layers and those of F0-adapter and standard runs for \AFourFzStd\%.
Between two seeds of the same condition they differed for \AFourSeedStd\% (standard), \AFourSeedAux\% (auxiliary head), and \AFourSeedFz\% (F0 adapter), averaged over the three seed pairs.

\FloatBarrier
\section{Software, models, and prompts}
\label{app:prompts}

\paragraph{Versions.}
Recognition used mlx-whisper 0.4.3 with the community conversions \nolinkurl{mlx-community/whisper-large-v3-mlx} and \nolinkurl{mlx-community/whisper-large-v3-turbo}; RQ3 and RQ4 used \nolinkurl{openai/whisper-small} at revision \texttt{973afd2}.
Alignment used the Montreal Forced Aligner 3.4.5 with its Korean acoustic model 3.0 and dictionary; acoustic measurement used Parselmouth 0.4.7 and AutoVOT 0.94.1; fine-tuning used PyTorch 2.14.1 and Transformers 5.24.1.

\paragraph{Correction prompt.}
All correction conditions used the same prompt; the transcript is inserted at \texttt{\{transcript\}}.
An English translation follows the prompt.

\begin{promptquote}
\kr{다음은 한국어 음성을 자동 음성 인식으로 받아 적은 전사 한 줄입니다. 오디오는 없습니다.}\\[2pt]
\kr{할 일: 소리를 잘못 알아들어 생긴 것으로 보이는 인식 오류만 최소한으로 고치세요.}\\
\kr{- 고칠 곳이 없거나 확신이 없으면 전사를 바꾸지 말고 그대로 출력하세요.}\\
\kr{- 새 내용을 더하지 말고, 문장을 다듬거나 어순·말투를 바꾸지 마세요.}\\
\kr{- 인식 오류가 아닌 표기 차이(숫자 표기 방식, 띄어쓰기, 문장부호)는 고치지 마세요.}\\
\kr{- 출력은 고친 전사 한 줄뿐입니다. 설명, 따옴표, 머리말을 붙이지 마세요.}\\[2pt]
\kr{전사:}\\
\texttt{\{transcript\}}
\end{promptquote}

\begin{promptquote}
The following is one line of a transcript of Korean speech produced by automatic speech recognition. There is no audio.\\[2pt]
Task: correct, minimally, only the recognition errors that appear to come from mishearing.\\
- If there is nothing to correct or you are not sure, output the transcript unchanged.\\
- Do not add content, and do not polish the sentence or change word order or style.\\
- Do not correct differences of notation that are not recognition errors (number format, spacing, punctuation).\\
- Output only the corrected transcript as one line, without explanations, quotation marks, or a preamble.\\[2pt]
Transcript:\\
\texttt{\{transcript\}}
\end{promptquote}

\paragraph{Judge questions.}
The judge model answered binary questions about each transcript; the routers used the first four.
Rule-plus-judge routing added a line with the positions flagged by the rule.
English translations follow the questions.

\noindent\begin{minipage}{\columnwidth}
\begin{promptquote}
\kr{전사: «…»}\\[2pt]
\kr{이 전사의 어절 가운데 한국어 단어로 성립하지 않거나 형태가 어색한 것이 있는가?} (\kr{있음} / \kr{없음})\\
\kr{이 전사의 조사·어미 호응과 어순이 한국어 문장으로 자연스러운가?} (\kr{어색함} / \kr{자연스러움})\\
\kr{이 전사에 문맥상 뜻이 통하지 않거나 주변 단어와 어울리지 않는 단어가 있는가?} (\kr{있음} / \kr{없음})\\
\kr{이 전사의 고유명사·숫자·단위 표기 가운데 소리를 잘못 받아 적은 것으로 보이는 것이 있는가?} (\kr{있음} / \kr{없음})\\
\kr{이 전사에, 한국어에 실제로 있는 단어이지만 발음이 비슷한 다른 단어를 받아 적은 것으로 보이는 어절이 있는가?} (\kr{있음} / \kr{없음})
\end{promptquote}
\end{minipage}

\begin{promptquote}
Transcript: «…»\\[2pt]
(1) Does any word of this transcript fail to be a Korean word, or have an awkward form? (yes / no)\\
(2) Are the agreement of particles and endings and the word order of this transcript natural for a Korean sentence? (awkward / natural)\\
(3) Does this transcript contain a word that makes no sense in context or does not fit the surrounding words? (yes / no)\\
(4) Does any proper noun, number, or unit in this transcript appear to be a mishearing? (yes / no)\\
(5) Does this transcript contain a word that is a real Korean word but appears to have been written in place of a different, similar-sounding word? (yes / no)
\end{promptquote}

%% file: tables_v2/t2_rq2.tex
\begin{table*}[t]
\centering\small
\begin{tabular}{lrrrrrr}
\toprule
 & \multicolumn{3}{c}{Stronger corrector (\texttt{\ModelStrong})} & \multicolumn{3}{c}{Cheaper corrector (\texttt{\ModelCheap})} \\
\cmidrule(lr){2-4}\cmidrule(lr){5-7}
Condition & CER (\%) & Corrector & Judge & CER (\%) & Corrector & Judge \\
\midrule
No correction & \TabTwoCerNoneStrong & -- & -- & \TabTwoCerNoneCheap & -- & -- \\
Full correction & \TabTwoCerFullStrong & \TabTwoCostFullGeminiStrong & -- & \TabTwoCerFullCheap & \TabTwoCostFullGeminiCheap & -- \\
Random, same call rate & \TabTwoCerRandRateStrong & \TabTwoCostRandGeminiStrong & -- & \TabTwoCerRandRateCheap & \TabTwoCostRandGeminiCheap & -- \\
Random, same total cost & \TabTwoCerRandCostStrong & \TabTwoCostRuleJudgeTotalStrong & -- & \TabTwoCerRandCostCheap & \TabTwoCostRuleJudgeTotalCheap & -- \\
Log-prob routing & \TabTwoCerLogprobStrong & \TabTwoCostLogprobGeminiStrong & -- & \TabTwoCerLogprobCheap & \TabTwoCostLogprobGeminiCheap & -- \\
Judge routing & \TabTwoCerJudgeStrong & \TabTwoCostJudgeGeminiStrong & \TabTwoCostJudgeJevStrong & \TabTwoCerJudgeCheap & \TabTwoCostJudgeGeminiCheap & \TabTwoCostJudgeJevCheap \\
Rule-plus-judge routing & \TabTwoCerRuleJudgeStrong & \TabTwoCostRuleJudgeGeminiStrong & \TabTwoCostRuleJudgeJevStrong & \TabTwoCerRuleJudgeCheap & \TabTwoCostRuleJudgeGeminiCheap & \TabTwoCostRuleJudgeJevCheap \\
\bottomrule
\end{tabular}
\caption{Text-only correction experiment: test CER and API cost pooled over the four layers (\TabTwoNUtts{} utterance-layers). Costs are in USD. Routed conditions send \TabTwoCallRate\% of utterance-layers to the corrector. The random-routing rows give expected CER; the cost of the same-call-rate row is that of one random run, and the same-cost row spends the total cost of rule-plus-judge routing on randomly chosen corrections, capped at correcting every utterance, and its cost column shows that total. Status: post hoc for the random-routing and log-prob comparisons, descriptive for the other values.}
\label{tab:rq2}
\end{table*}

%% file: tables_v2/t4_decoding.tex
\begin{table*}[t]
\centering\small
\begin{tabular}{lrr}
\toprule
Layer & Library default & VAD trim \\
\midrule
large-v3, clean & \TabFourDecOneWlThreeClean{} [\TabFourDecOneLoWlThreeClean, \TabFourDecOneHiWlThreeClean] & \TabFourDecTwoWlThreeClean{} [\TabFourDecTwoLoWlThreeClean, \TabFourDecTwoHiWlThreeClean] \\
large-v3, babble & \TabFourDecOneWlThreeNoisy{} [\TabFourDecOneLoWlThreeNoisy, \TabFourDecOneHiWlThreeNoisy] & \TabFourDecTwoWlThreeNoisy{} [\TabFourDecTwoLoWlThreeNoisy, \TabFourDecTwoHiWlThreeNoisy] \\
large-v3-turbo, clean & \TabFourDecOneWlThreeTurboClean{} [\TabFourDecOneLoWlThreeTurboClean, \TabFourDecOneHiWlThreeTurboClean] & \TabFourDecTwoWlThreeTurboClean{} [\TabFourDecTwoLoWlThreeTurboClean, \TabFourDecTwoHiWlThreeTurboClean] \\
large-v3-turbo, babble & \TabFourDecOneWlThreeTurboNoisy{} [\TabFourDecOneLoWlThreeTurboNoisy, \TabFourDecOneHiWlThreeTurboNoisy] & \TabFourDecTwoWlThreeTurboNoisy{} [\TabFourDecTwoLoWlThreeTurboNoisy, \TabFourDecTwoHiWlThreeTurboNoisy] \\
Pooled & \DecOneGainDiff{} [\DecOneGainLo, \DecOneGainHi] & \DecTwoGainDiff{} [\DecTwoGainLo, \DecTwoGainHi] \\
\bottomrule
\end{tabular}
\caption{Change in the CER gain of full correction with the cheaper corrector when the test set is re-decoded, relative to the original greedy decoding (percentage points; positive values mean a larger gain). Brackets: 95\% CIs over 280 clusters. No equivalence test was run. Status: post hoc.}
\label{tab:decoding}
\end{table*}